# *CiviTrace AI: Coarse-to-Fine Evidence Verification for Citizen Civic-Issue Reporting*

*Mariatherasa V*[1]
*AP/AI&DS*
*mariyatherasa066@gmail.com*

*Reshmi G*[2]
*reshmi.g98765@gmail.com*

*Mohamed Nifras S.S*[3]
*mohammed.nifras.000555@gmail.com*

*Poovarasan K*[4]
*kppoovarasan1006@gmail.com*

*Punith Kumar K*[5]
*punithkumar3254@gmail.com*

*Pragatheesvar A*[6]
*pragatheesvar.codes@gmail.com*

Department of Artificial Intelligence and Data Science

Dhanalakshmi Srinivasan College of Engineering (Autonomous), Coimbatore

Tamil Nadu, India.

https://github.com/pragatheesvar-A/CiviTrace_AI

## *Abstract*

*The public can use their smartphones to report issues like potholes and other street damage, accumulated waste and faulty infrastructure. However, validating these reports is a challenge for authorities, who also need to filter out false or unrelated complaints. CiviTrace AI is a web and Android based application developed to support authorities in this endeavour, using a **multi-step evidence verification framework**. First, the application detects any face and screens in the reported images. Next, images categorized in the report are identified using a **CLIP-based scene gate**. Issue specific YOLOv8 models are then used to detect the exact issue reported. Evidence scores of these model predictions are then calculated to assess the confidence of predictions. Reports requiring more manual investigation are flagged based on **evidence trust scores**, assessed using 7 different visual and contextual pieces of evidence. For checking duplicates, SHA-256 and perceptual hashing is used, and to verify reported images that may be of the same issue, SIFT and RANSAC are used. This platform can also track reports to see if any progress has been made towards resolving the reported issue.*

*This system has an AI based civic chatbot, CIVIA. This chatbot uses **intent recognition and retrieval-augmented generation (RAG)** to provide information about the city. Intent recognition was evaluated with 42 questions in a ‘fresh’ test and 60 questions in a ‘test’ set with 16 distinct intents. Correct responses were given for 67% and 68% of questions, respectively. CIVIA successfully identified 7 out of 8 off topic questions in the fresh test and 10 of 10 in the test set. 20 queries were used to test retrieval augmented generation. For these queries, the most relevant passage was ranked first 87% of the time, and ranked 1st, 2nd or 3rd in all cases, with a **mean reciprocal rank of 0.93**. No passage was retrieved for queries about topics which were out of scope.*

*Evaluation of the vision models using public datasets resulted in manhole mAP50 score of 0.895, flooding of 0.839, water leak of 0.835 and waste of 0.830. A model detecting broken traffic lights had a mAP50 score of 0.566. Detected road damage scores varied from 0.248 to 0.627. For cracks in the road, the model’s precision score was 0.862, however the model’s recall score was 0.065, meaning very few road cracks were detected. After fine-tuning the manhole model with 640 input resolution its mAP50 score increased from 0.822 to 0.895. Based on these results, we have been successful in creating an **end-to-end system***

*composed of computer vision, evidence verification, civic chatbot and retrieval models. To better understand performance in various civic environments, **more extensive testing using more questions is required**.*

# 1 Introduction

Complaints previously phoned in to the municipality are now filed on smartphone apps. Users can take pictures of a damaged street or leak in a pipe, which is automatically geolocated and time stamped. This though, has drawbacks. Reports can easily be filed with fake locations, photos downloaded from the internet, duplicates, etc. and sometimes residents may report on things that are not the responsibility of the municipality to resolve. Processing each of these reports is time consuming and costly to the municipality and can result in delays and longer response times to residents with legitimate complaints.

## 1.1 Problem Statement

Given a photograph, category, location and description of an incident, ***determine the level of trustworthiness of the report***. Show this level of trust to both the citizen and officer. Continue to assess trust as more evidence becomes available. If the system is uncertain about a report, it should still make it visible to both citizens and officers.

## 1.2 Motivation

Two approaches are normally taken: manually looking at each case, or using a single classifier to accept or reject images. A classifier which fails as obviously as recognizing a picture of a sink in a bathroom as a leak in a wall ruins user confidence in the application. During development we learned that ***showing uncertainty to the user is just as important*** as the performance of the classification algorithm.

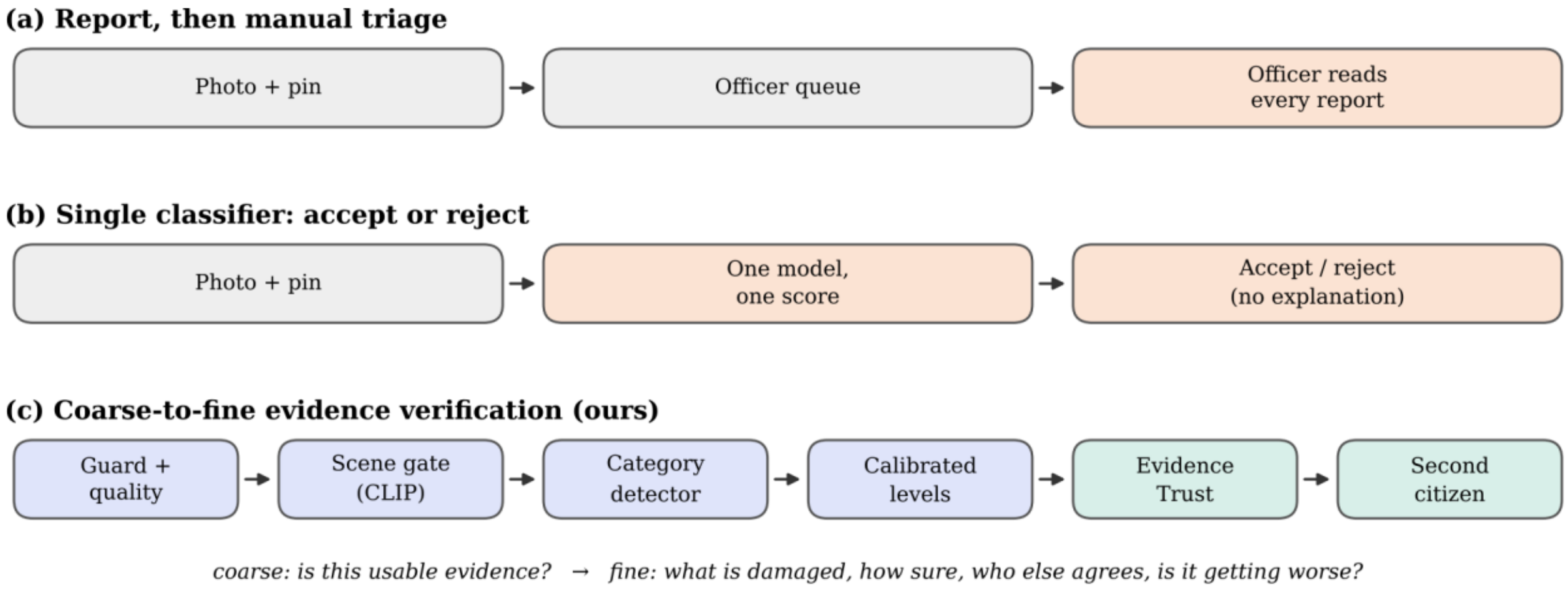

**Figure 1:** Methods of verifying reports. Manual triage is done entirely by officers. A single classifier makes a decision by squeezing out the uncertainty. Coarse-to-fine verification uses a sequence of increasingly more specific checks and the cases about which uncertainty remains are presented to officers.

## 1.3 Objectives

1. Give live feedback as things are being reported, colour coded based on the precision of the location.

2. Report on the test results for detectors created for each of 7 categories of civic issues.
3. Reject **duplicate**, indoor, private or poor-quality reports, without rejecting the honest report itself.
4. Keep reporters' identity confidential while getting a second citizen's verification.
5. Keep a record of the damage reported at a location over time to assess any improvement.

### 1.4 Contributions

This work focuses on ***addressing trust issues with civic reporting***. To address this issue, we assembled multiple pieces of work: (i) three-color live status display; (ii) scope checking on a public infrastructure; (iii) ***privacy preserving independent verification***; (iv) progress reporting while protecting scope comparison; and (v) analysing reasons why models fail. We have not invented the perceptual hashing, ***CLIP*** or ***SIFT*** based detector used in this work.

## 2 Background and Related Work

### 2.1 Citizen Reporting Platforms

**FixMyStreet** [1] and SeeClickFix [2] take photos with embedded location and send them to the appropriate public agency. Street Bump [3] used users’ smartphone accelerometers to determine road quality, rather than photo images. CitySolution [4] uses deep learning to categorize complaints made by the public on a mobile app, to assign them to various departments within the city council. Our analysis of these applications is qualitative and other apps have not been analysed.

### 2.2 Road Damage and Hazard Detection

Maeda et al. [5] first developed a road damage dataset based on smartphone images, and was later expanded to other countries [6] – [9]. Transferability across different countries is currently a major challenge [7], and several public competitions have been organized to find the best approach [6], [9]. Recently, **YOLOv8** was used to locate various road defects, such as potholes and manholes [10] – [12]. Trash is also a widespread issue, and the TACO dataset is available for detection [13].

### 2.3 Object Detectors

Two-stage detectors like Faster R-CNN [14] first generate region proposals then classify them. On the other hand, YOLO-based detectors [15] predict boxes on the first pass and can be used in an interactive setting. Here we evaluate the performance of **YOLOv8** [16] in comparison to **YOLO11** [17] and **YOLOv12** [18]. RT-DETR [19], a transformer-based detector, was also considered but not completely developed.

### 2.4 Vision-Language Models, Text Embeddings and Confidence

CLIP [20] measures how well a text describes an image, so it’s possible to check the content of an image without using annotated training data. We use Sentence-BERT [21] style embeddings for texts using **MiniLM** as the text encoder [22]. Often the prediction score of neural nets does not correspond to accuracy [23]. Thus, we define operating points for different categories using some unseen data and avoid interpreting raw scores as probabilities.

### 2.5 Image Matching and Duplicate Detection

Near **duplicate** detection is surveyed in [24] and image hashing is surveyed in [25]. Large scale tests comparing different perceptual similarity measures is surveyed in [26]. Hashes determine if two files depict the same image. We use **SIFT** features [27] with **RANSAC** geometric verification [28] in our second citizen test to determine if two photos depict the same physical location. Faces are detected using **YuNet** [29].

# 3 System Architecture

***CiviTrace AI has four layers***, shown in Figure 2. The presentation layer consists of a React based web app and an ***Android app (mainly Mobile app but running on the Web)*** with a separate authority console. The application layer runs as an asynchronous ***FastAPI***. This has the ***AI verification pipeline*** running locally on the server model files. Lastly, there is a data layer which houses the relational database, model weights and other images.

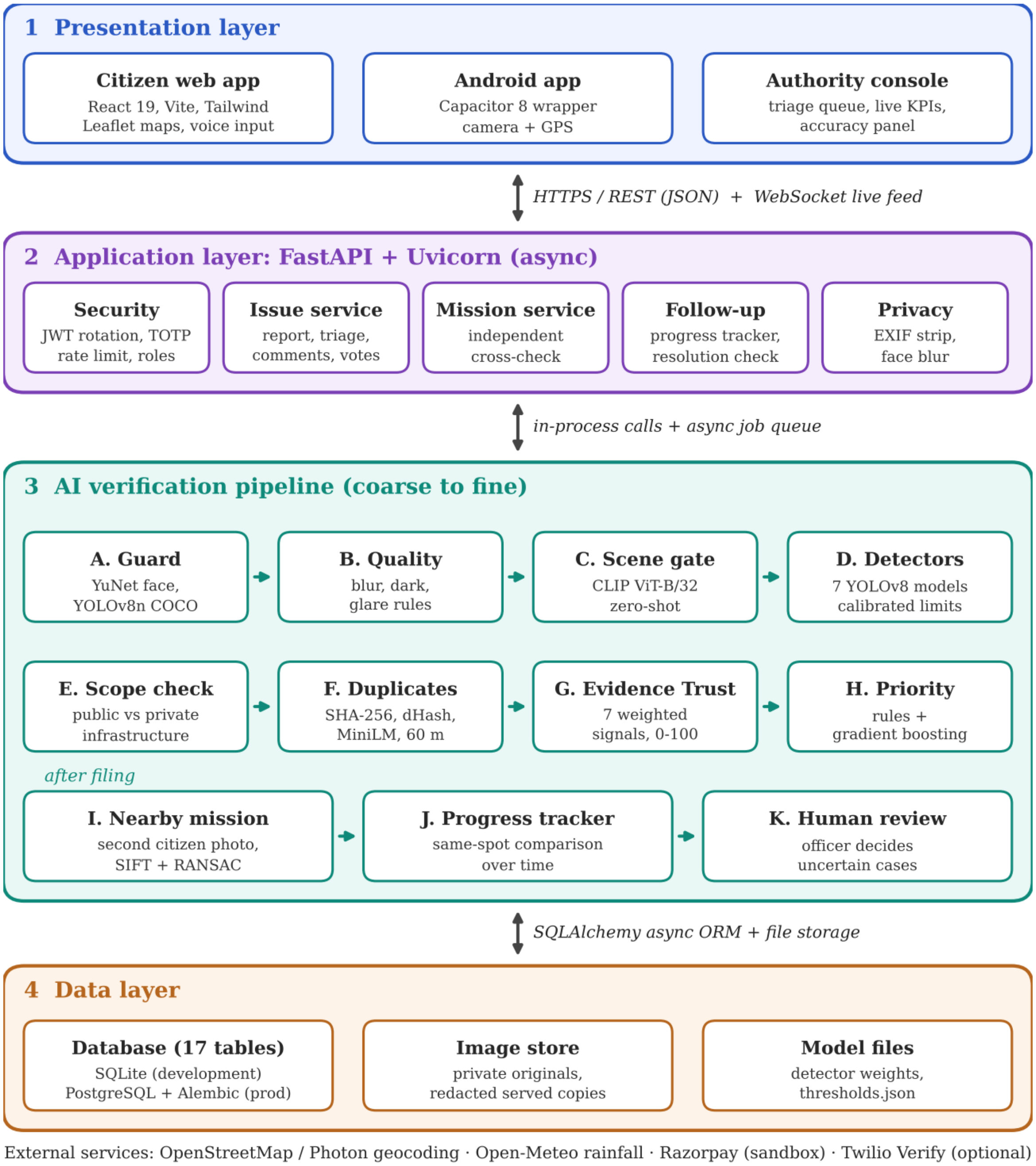

**Figure 2: Full system architecture** of CiviTrace AI: presentation, application, AI verification and data layers.

### 3.1 Modules

**Table 1:** Server modules and their responsibilities**.**

| Module | Responsibility |
| --- | --- |
| **Authentication** | Short-lived access tokens with rotating refresh tokens, account lockout, authority users can use TOTP two-factor, rate limiting, security headers, role-based access control. |
| **Issue service** | Report creation, status changes, votes, comments, priority and audit log. |
| **Verification** | Guard, quality, scene gate, detector, evidence checks and the final state. |
| **Mission service** | Opens missions, filters responders, compares the second photograph. |
| **Follow-up** | Baseline snapshots, same-spot test, damage trend, resolution check. |
| **Privacy** | This takes off camera metadata and blurs faces on served copies. It keeps the original, un-blurred image. |
| **Payments** | Razorpay sandbox only; live keys are refused. (test Api Keys) |

### 3.2 Data Model

The database has **17 tables** managed with SQLAlchemy and, for PostgreSQL, Alembic migrations.

**Table 2:** Database tables grouped by purpose**.**

| Group | Tables |
| --- | --- |
| Accounts | users, refresh tokens, OTP codes |
| Reports | issues, votes, comments |
| Verification | evidence checks, evidence missions, mission responses, issue snapshots, resolution verifications |
| Oversight | human reviews, triage feedback, audit log, AI jobs |
| Payments | payment orders, payment transactions |

### 3.3 End-to-End Flow

1. The citizen takes a photo. The frames go to the server, which adds guarding messages, quality indicators and boxes on the frame.
2. The citizen uploads photo, description, category, location and time of the picture.
3. The server makes two copies of the photo (one full and one redacted) and runs scene gate and category detectors on the redacted photo.
4. After running checks for **duplicate** records and inconsistencies, the system establishes **Evidence Trust score** and assigns a priority level.
5. The report is marked as **Verified**, **Needs Review**, or **Rejected**. Citizens nearby may be assigned to review the situation.
6. An officer selects reports from a prioritized queue, as update messages are sent to clients via a WebSocket connection.
7. Progress and resolution of the incident are updated when additional photos of the site are taken.

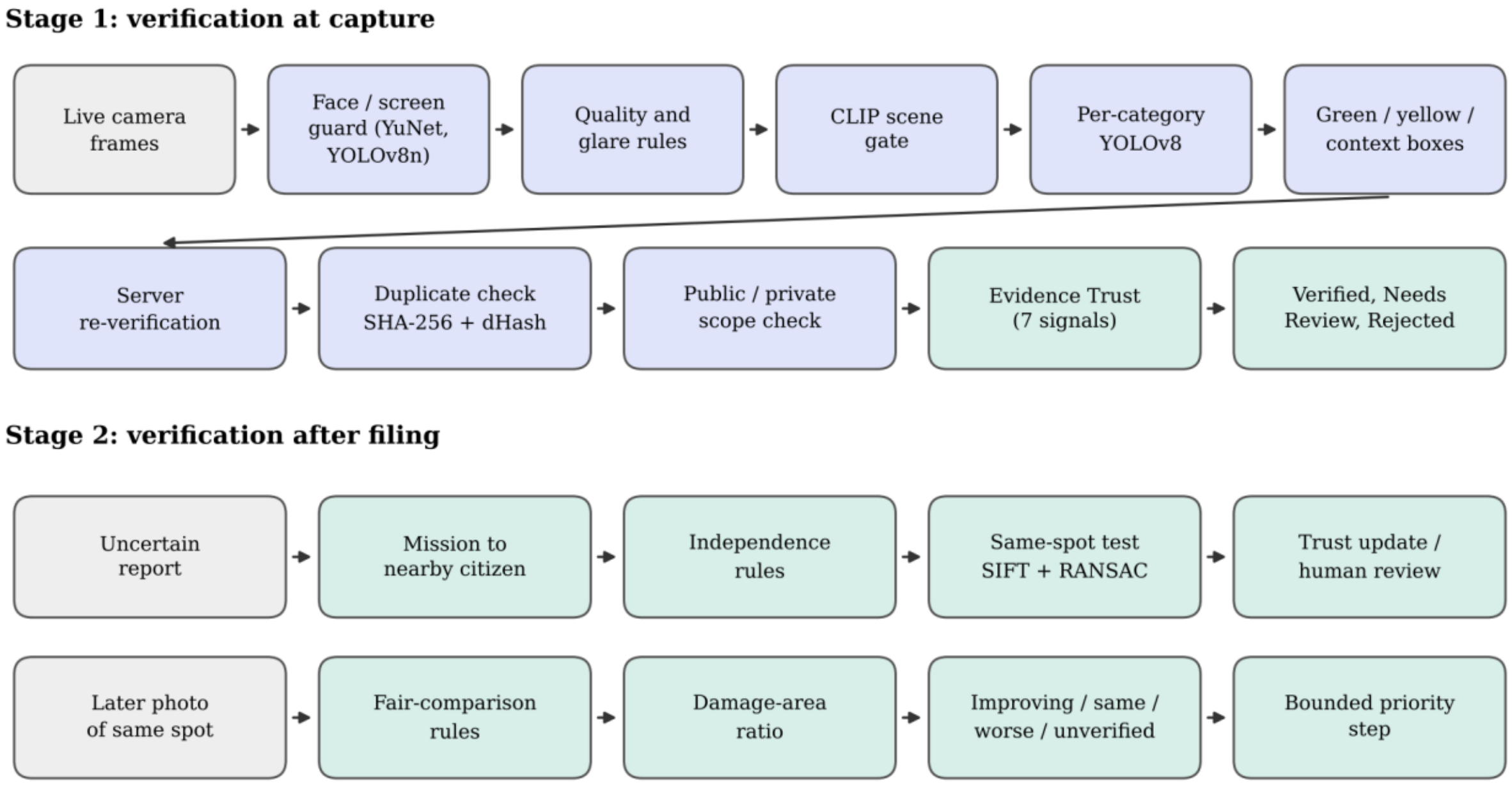

**Figure 3: The two verification stages.** Stage 1 runs at capture and filing; stage 2 runs after filing.

# 4 Technology Stack and Tools

**Table 3:** Software used, with the versions pinned in the project.

| Area | Technology | Version |
| --- | --- | --- |
| Frontend | React; React Router; Leaflet and react-leaflet | 19; 7; 1.9 and 5 |
| Build and style | Vite; Tailwind CSS | 6; 3.4 |
| Mobile | Capacitor (Android) | 8 |
| Web server | FastAPI; Uvicorn; websockets | 0.135.2; 0.42.0; 15.0.1 |
| Data | SQLAlchemy (async); aiosqlite; asyncpg; Alembic | 2.0.52; 0.22.1; 0.32.0; 1.20.0 |
| Validation, security | Pydantic; python-jose; bcrypt | 2.12.3; 3.5.0; 5.0.0 |
| Deep learning | PyTorch; Transformers; Sentence-Transformers | 2.9.0; 5.4.0; 5.3.0 |
| Vision | Ultralytics; OpenCV; Pillow | 8.4.131; 4.12.0.88; 12.0.0 |
| Classical ML | scikit-learn; NumPy | 1.8.0; 2.2.6 |
| Deployment | Docker (Container) | 29.8.2 |
| Training hardware | NVIDIA RTX 4050 laptop GPU, 6 GB | 616.56; 12.6 |
| Figures | Matplotlib and Seaborn | 3.11.2 |

**Table 4:** Models in the system and their training status.

| Component | Model | Training status |
| --- | --- | --- |
| Scene gate, image similarity | CLIP ViT-B/32 | pretrained, zero-shot |
| Road damage, water, flood, traffic | YOLOv8s | trained (640 px, 50 epochs) |
| Manhole, waste, street light | YOLOv8n | (640 px, 50 epochs), (640 px, 20 epochs), (320 px, 20 epochs) |
| Face guard | YuNet | pretrained |
| Screen, person, fixture | YOLOv8n (COCO [30]) | pretrained |
| Text classifier, embeddings | all-MiniLM-L6-v2 | pretrained |
| Base priority | Gradient boosting | **synthetic data only** |

External services used are OpenStreetMap tiles, Photon geocoding, Open-Meteo rainfall data, Razorpay sandbox and optionally Twilio Verify. **Scene gate**, detectors and embeddings are run locally.

# 5 Data Sources and Preparation

## 5.1 Where the Data Came From

All of the training data used for this detector were obtained from public datasets downloaded from **Roboflow Universe** [31]. On this site, users share object detection datasets with labels in YOLO format. According to the project’s repository, the data has a CC BY 4.0 license; however, please review the actual license before using the data in any redistribution. For testing negative samples, COCO val2017 [30] was used. No training or testing data was collected by the authors and the authors do not claim ownership of any of the images.

**Table 5:** Roboflow Universe datasets (workspace/project and version).

| Detector | Source | Ver. |
| --- | --- | --- |
| Road damage | bowee-vision-company/rdd-oxhpg | 9 |
| Manhole | hazard-road-detection/manhole-v6vat | 3 |
| Waste | garbage-detection-czeg5/garbage_detection-wvzwv | 18 |
| Water leak | pipe-leak/pipe-leak-yshqq | 6 |
| Flood | arnab03-pbbfg/flood-img-jpwgi | 3 |
| Traffic | vkrdefectedobjects/defected_traffic_objects | 11 |
| Street light | godspeed-yqpeo/damaged-lights | 1 |

**Table 6:** Images per split for the deployed detectors.

| Detector | Train | Validation | Test | Total |
| --- | --- | --- | --- | --- |
| Road damage | 7,264 | 1,019 | 311 | 8,594 |
| Manhole | 2,409 | 85 | 27 | 2,521 |
| Waste | 3,669 | 260 | 258 | 4,187 |
| Water leak | 2,970 | 287 | 142 | 3,399 |
| Flood | 1,075 | 307 | 154 | 1,536 |
| Traffic | 749 | 87 | 73 | 909 |
| Street light | 1,581 | 92 | 0 | 1,673 |

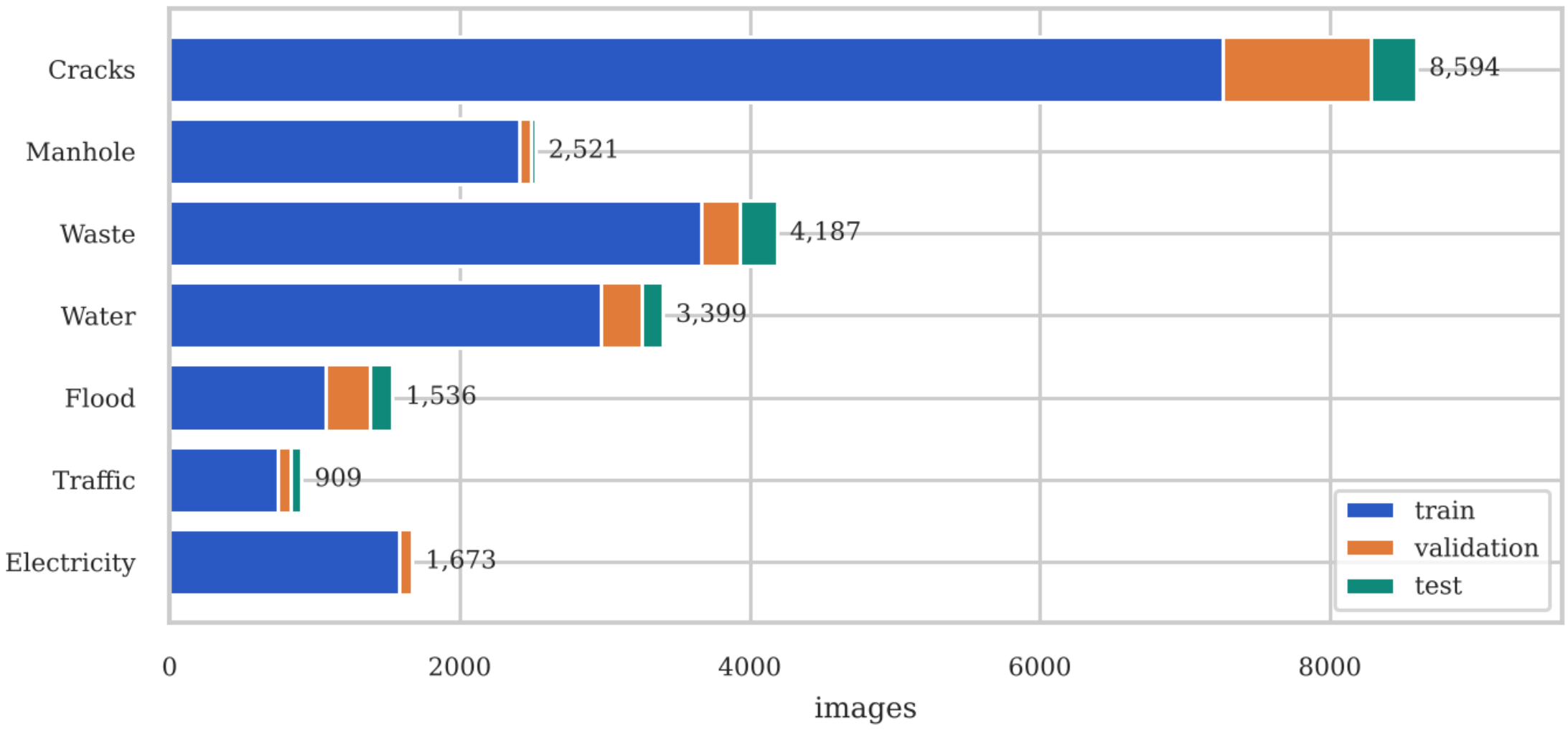

**Figure 4: Dataset sizes and splits.** Several test sets are small, which widens the uncertainty on their scores.

### 5.2 Preparation

Images were processed with the YOLO labels; for each object a class index is stored along with normalized bounding box or polygon. Images are resized to 320, 640 or 800 width (training size used in the network) and default augmentations of Ultralytics are used including mosaic. This includes ‘house’, ‘intact light’, ‘working light’ class to distinguish damage from these classes, which are never outputted as damaged.

### 5.3 Data Leakage Found and Fixed

When the 1,673 street-light images were merged and then randomly split, 22 of the 114 validation images and 63 of the 251 test images were found to be duplicates of training images. Merging images based on **perceptual hash** (Hamming distance up to 6) before splitting (1,308 / 114 / 251) removed these duplicates. On this clean split, a separate 20-epoch, 320-pixel model was trained and achieved precision of 0.926, recall of 0.880 and **mAP50** of 0.929. Since the weights of this model have not been deployed, these values do not characterize the performance of the system.

## 6 Methodology and Approach

### 6.1 Preliminaries

A report contains a photo, category, location, capture time and text. There are 7 categories: Roads, Water, Waste, Electricity, Safety, Flooding and Traffic. Each category has a detector and scene prompt. ***Verification comprises several stages***. Each stage can end the verification process, continue to the next stage, or mark the report for review.

**Table 7:** Detector target for each category.

| Category | Detector finds |
| --- | --- |
| Roads | pothole; crocodile, longitudinal and lateral crack |
| Water | visible water leak |
| Waste | uncollected waste |
| Electricity | non-working street light (lit lamp is context) |
| Safety | manhole |
| Flooding | flood water (house is context) |
| Traffic | damaged traffic light (intact light is context) |

## 6.2 Stage A: Guard and Image Quality

A **YuNet** face finder along with a COCO trained YOLOv8n, help to distinguish whether there is a face or screen in the frame. On live frames this runs on every third frame. The image statistics on blur, glare, washed out, and dark frames are also computed. Glare is flagged when the percentage of pixels at or above 250 is greater than 3% and the mean brightness is less than 60, or if greater than 7% and mean brightness is less than 90.

## 6.3 Stage B: Scene Gate

CLIP compares frames with positive prompts of the user selected category, along with negative prompts like household sink and plain wall. Let v be the image embedding and t the prompt embedding, similarity is given by:

$$sim(v, t) = \frac{v \cdot t}{\|v\| \, \|t\|} \tag{1}$$

The prompts and threshold used in this example were selected by the user.

## 6.4 Stage C: Detection and Display Rules

The detector outputs boxes, confidence scores and class predictions. The IoU value used for NMS is 0.45. Errors primarily consist of poor predictions on objects we aren’t interested in detecting. To alleviate some of these we filter out boxes where the area of the overlapping bounding box of the same class is more than 85% of its area, water bounding boxes which are larger than 60% of the image size with a confidence score of 0.5 or less and crack bounding boxes which are larger than 50% of the image size with a confidence score of 0.6 or less.

## 6.5 Stage D: Calibrated Green Limit

For each detector, precision is calculated on the validation split across all confidence levels of the candidates. The **green limit** is the confidence value that gets to the target precision, with a lower bound of 0.25, i.e.:

$$c_{green} = max(\, 0.25, min\,\{\, c : P_{val}(c) \geq 0.85 \,\}\,) \tag{2}$$

This value is then re-measured on the test split, which was not used to define this value. Boxes higher than this value are green. Boxes between this value and the floor are yellow (needs verification), and boxes showing context are white.

## 6.6 Stage E: Public-Infrastructure Scope Check

***Only public and government problems can be reported***. Reports consist of up to five signals: the reporter’s answer; CLIP share scores (with a maximum of 0.60) for private inside areas, private compounds and public outdoor spaces; presence of household fixtures as determined by COCO YOLOv8n; presence of words in English and select words in Tamil; and optionally near the location in OpenStreetMap. A report is deemed out of scope if the reporter has declared it as private or if there are multiple, independent private signs. Mixed reports are routed to an officer.

## 6.7 Stage F: Duplicate Detection

Duplicate images are matched using **SHA-256** for exact duplicates and difference hash (**D-Hash**) for images that have been resized/recompressed. Two D-Hashes are compared using the Hamming distance between them:

$$d_H(a,b) = \sum_{i=1}^{n} |a_i - b_i|; \quad duplicate\ if\ d_H \leq 6 \tag{3}$$

A new report created within 60 m of an open issue of the same category will be associated with the open issue based on its similarity to the open issue as determined by its **MiniLM** embeddings.

## 6.8 Stage G: Evidence Trust Score

Seven signals s, each from 0 to 1, are mixed with hand-set weights w summing to one, combined with the reporter's history r and converted to the scale 0-100:

$$T = 100 \times ( 0.9 \sum_{k=1}^{7} w_k s_k + 0.1\, r ) \tag{4}$$

**Table 8:** Signal weights.

| Signal | Weight |
| --- | --- |
| Photo relevance | 0.26 |
| Text–image agreement | 0.16 |
| GPS consistency | 0.16 |
| Image novelty | 0.14 |
| Nearby supporting reports | 0.12 |
| Sensor data | 0.10 |
| Capture time | 0.06 |

Relevance and novelty act as gates which can cause humans to evaluate a case. ***T is a decision support tool; it is not a probability***.

## 6.9 Stage H: Priority

An initial level is determined by a gradient-boosting classifier. Based on certain conditions (distance to school/hospital, issue age, breach of service, citizen confirmation, rainfall, number of affected users) the initial value is adjusted. Each override is logged in the audit trail. The initial base level was constructed using synthetic data and, hence, accuracy is not guaranteed.

## 6.10 Stage I: Independent Cross-Verification Mission

For evidence that’s uncertain, with a level of trust of 20 or more (with the exception of evidence from a screen, person, reused, or bad frame) a 48-hour mission is created by the system. Officers can also create missions. Nearby users will see only the category, approximate location (about 110m) and the distance to it, never the photo, actual address or user who created it.

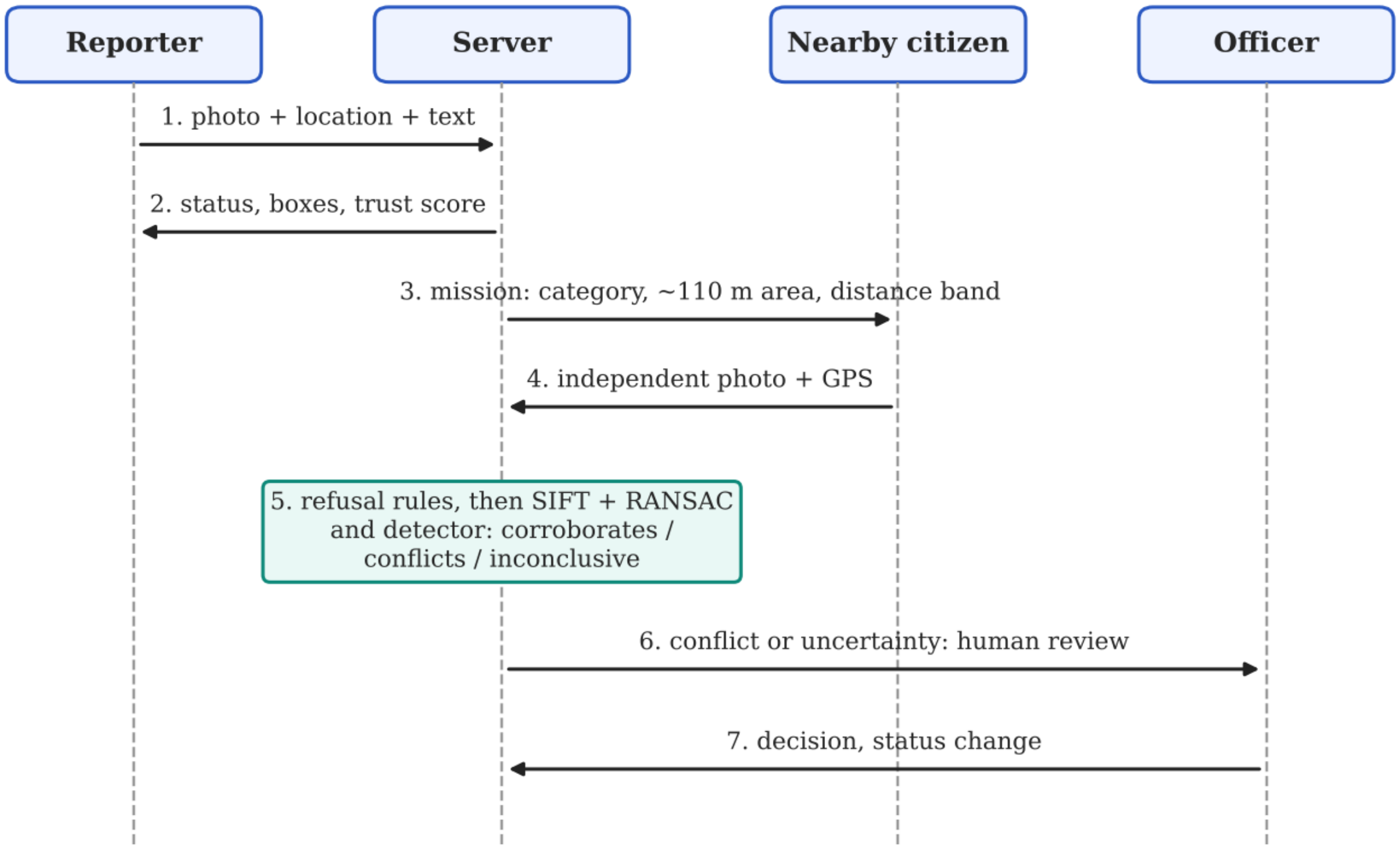

**Figure 5: Sequence of an independent verification mission.**

Answers submitted by the reporter or repeat responders, answers matching **SHA-256** or **dHash** of a stored file, with a GPS accuracy value worse than 100 meters, taken more than 75 meters away or taken more than 15 minutes before, having incompatible capture times, with blur or lack of clarity, or having some other obvious issue, are excluded. The formula for distance is the Haversine formula.

$$d = 2R \cdot \arcsin \sqrt{( \sin^2(\Delta\varphi/2) + \cos\varphi_1 \cos\varphi_2 \sin^2(\Delta\lambda/2) )} \tag{5}$$

Two images are the same spot if they yield more than 20 **SIFT** key point matches with **RANSAC** and the similarity score using the CLIP model is at least 0.70. Since other locations may also be similar, 0.70 is only a minimum score. To verify the answer, if the spot fails the scene check and no identification can be made, it’s inconclusive. Each of the next two strongest support images can help to verify up to 40% of the remaining uncertainty:

$$T_{new} = T + 0.4\, q\, (100 - T) \tag{6}$$

***A report is never rejected for a conflicting answer***, only 30% reduction occurs and human verification begins.

### 6.11 Stage J: Damage Progress Tracker

Users first upload a photo to establish a baseline. Up to three photos uploaded most recently for that location are analyzed against new photos. The area of the problem box(es) on the photo determines the level of damage (Damage a). Validation is not possible if the location of the photo cannot be found, if less than 25 inliers match with the detector, if the distance exceeds 60m, if the photo is of bad quality or if there is no detector available. If the requirements are met the noise floor $\tau$ is (0.05 Safety, 0.30 Waste, 0.10 other):

$$worsening\ if\ a_{after} \geq 1.3\, a_{before}\ and\ \Delta a \geq \tau \tag{7}$$

$$improving\ if\ a_{after} \leq 0.7\, a_{before}\ and\ |\Delta a| \geq \tau \tag{8}$$

Priority is increased by one step to high when a user other than the reporter of the original issue reports an issue with a confidence level greater than 0.6. This is permitted a maximum of once in 24 hours.

## 6.12 Algorithm Summary

**Table 9:** Coarse-to-fine verification in order.

| Step | Operation | Possible outcome |
| --- | --- | --- |
| 1 | Guard: face, person or screen in frame | warn / reject |
| 2 | Quality: blur, darkness, glare | warn |
| 3 | CLIP scene gate for the category | review |
| 4 | Category detector and box clean-up | green / yellow |
| 5 | Scope signals | out of scope / review |
| 6 | Duplicate and location checks | cluster / review |
| 7 | Evidence Trust and priority | score, level |
| 8 | Mission if uncertain | raise or lower trust |
| 9 | Progress tracking over time | worsening / improving / unverified |

# 7 Evaluation Metrics

A predicted box, p, is compared to its class matching ground truth box, g, using intersection over union.

$$IoU = \frac{area(B_p \cap B_g)}{area(B_p \cup B_g)} \tag{9}$$

A true positive is defined as having an IoU of at least 0.5. False positives are predicted boxes with no ground truth match and false negatives are ground truth boxes with no predicted match. **Precision** is defined as: [32] **Recall** is:

$$Precision = \frac{TP}{TP + FP} \tag{10}$$

$$Recall = \frac{TP}{TP + FN} \tag{11}$$

The **F1 score** is their harmonic mean:

$$F_1 = 2 \times \frac{Precision \times Recall}{Precision + Recall} \tag{12}$$

The interpolated precision value of the Precision-Recall curve determines the **Average Precision**.

$$AP = \int_0^1 p_{interp}(r)\, dr, \; p_{interp}(r) = max\, p(r')\, for\, r' \geq r \tag{13}$$

**mAP50** averages class wise Average Precision at an IoU threshold of 0.50. **mAP50-95** averages class wise Average Precision across 10 different IoU thresholds from 0.50 to 0.95, increasing in increments of 0.05. This rewards boxes which are tighter than 0.50 IoU.

$$mAP50 = \frac{1}{N} \sum_{i=1}^{N} AP_i(0.5) \tag{14}$$

$$mAP50-95 = \frac{1}{10N} \sum_{i=1}^{N} \sum_{t \in \{0.50,\ldots,0.95\}} AP_i(t) \tag{15}$$

# 8 Experimental Setup

Training of the detectors was done with Ultralytics **YOLOv8** using RTX 4050 (6 GB), library automatic optimizer and early stopping. Scores in tables have been calculated using test splits of detectors not used during training. Many runs were evaluated on test splits and many of these have been saved. The street-light detector does not have a test split and therefore its validation score is reported. Seven detector models deployed on edge devices have been re-evaluated using the original test images on CPU for this report. **Precision**, recall and **mAP50** results showed less than 0.003 difference and calibration thresholds differed less than 0.001 with respect to the results saved in the project.

**Table 10:** Training settings of the deployed detectors.

| Detector | Image size | Epochs set | Batch | Started from |
| --- | --- | --- | --- | --- |
| Road damage | 640 | 50 | 12 | own earlier run |
| Manhole | 640 | 50 | 16 | earlier manhole model |
| Waste | 640 | 20 | 16 | earlier waste model |
| Water leak | 640 | 20 | 8 | earlier water model |
| Flood | 640 | 20 | 12 | YOLOv8s-seg |
| Traffic | 800 | 80 | 8 | YOLOv8s |
| Street light | 320 | 20 | 16 | YOLOv8n |

# 9 Results

## 9.1 Detection Accuracy per Class

**Table 11:** Deployed detectors: test-split scores (street light: validation split).

| Class | Precision | Recall | F1 | mAP50 | mAP50-95 |
| --- | --- | --- | --- | --- | --- |
| Manhole | 0.955 | 0.838 | 0.893 | 0.895 | 0.661 |
| Light working (context) | 0.834 | 0.882 | 0.857 | 0.864 | 0.399 |
| Flood water | 0.849 | 0.786 | 0.817 | 0.839 | 0.710 |
| Water leak | 0.857 | 0.736 | 0.792 | 0.835 | 0.575 |
| Waste | 0.856 | 0.766 | 0.808 | 0.830 | 0.496 |
| Intact light (context) | 0.770 | 0.767 | 0.768 | 0.756 | 0.597 |
| Pothole | 0.625 | 0.616 | 0.620 | 0.627 | 0.312 |
| Light not working | 0.853 | 0.487 | 0.620 | 0.580 | 0.251 |
| Damaged light | 0.569 | 0.600 | 0.584 | 0.566 | 0.356 |
| House (context) | 0.566 | 0.434 | 0.491 | 0.449 | 0.234 |
| Crocodile crack | 0.455 | 0.404 | 0.428 | 0.415 | 0.175 |
| Longitudinal crack | 0.389 | 0.338 | 0.362 | 0.291 | 0.115 |
| Lateral crack | 0.425 | 0.320 | 0.365 | 0.248 | 0.106 |

***The best results are for manhole detection***. Some results for water waste, leaks and flood water have potential for use. For road cracks, lateral cracks have an **mAP50** of 0.248. Out of service street lights which would fall into the category of electricity have a recall of 0.487 and precision of 0.853.

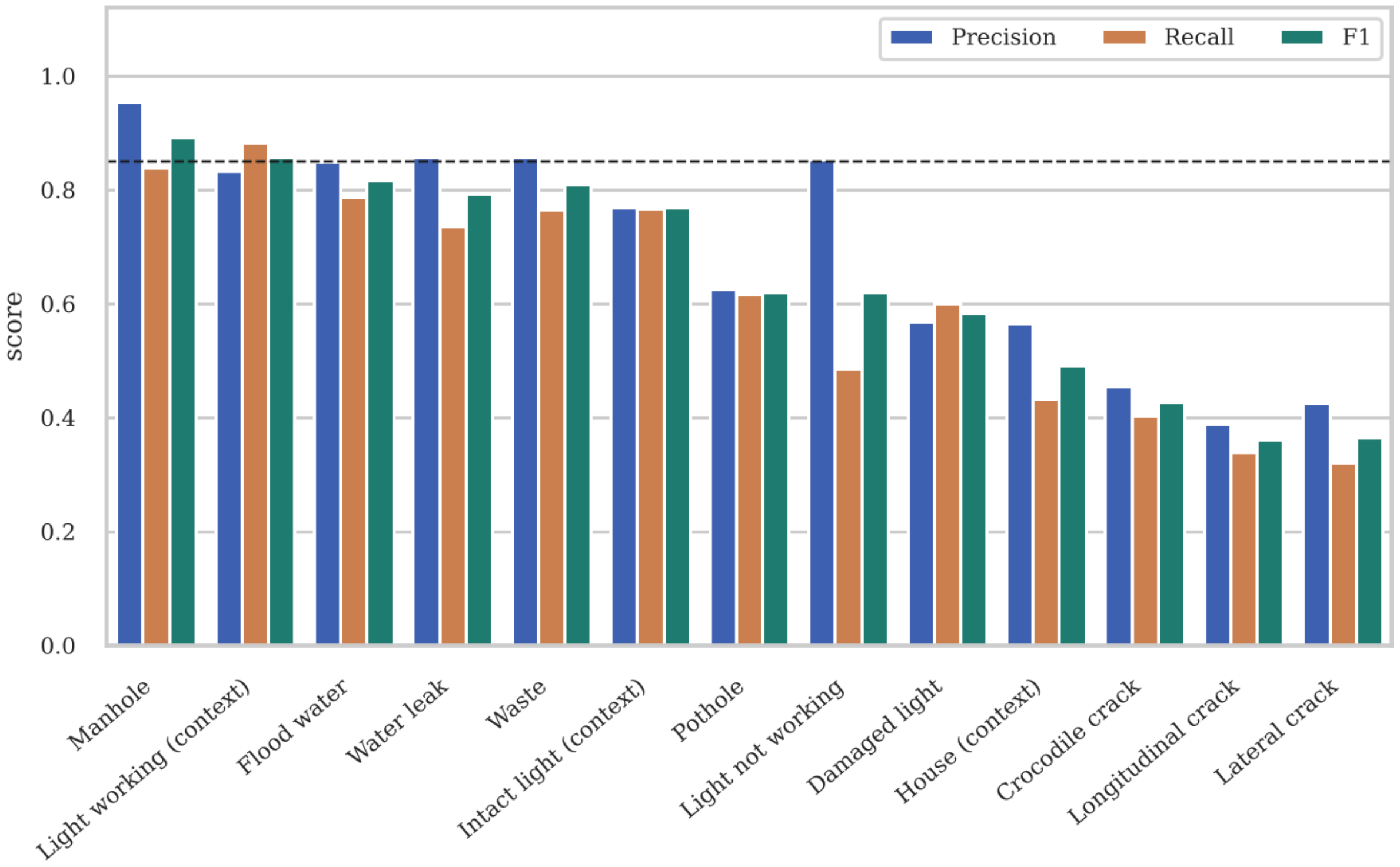

**Figure 6:** Precision, recall and F1 for each class. The green line represents 0.85 precision, the target for green boxes, evaluated at the highest F1 value.

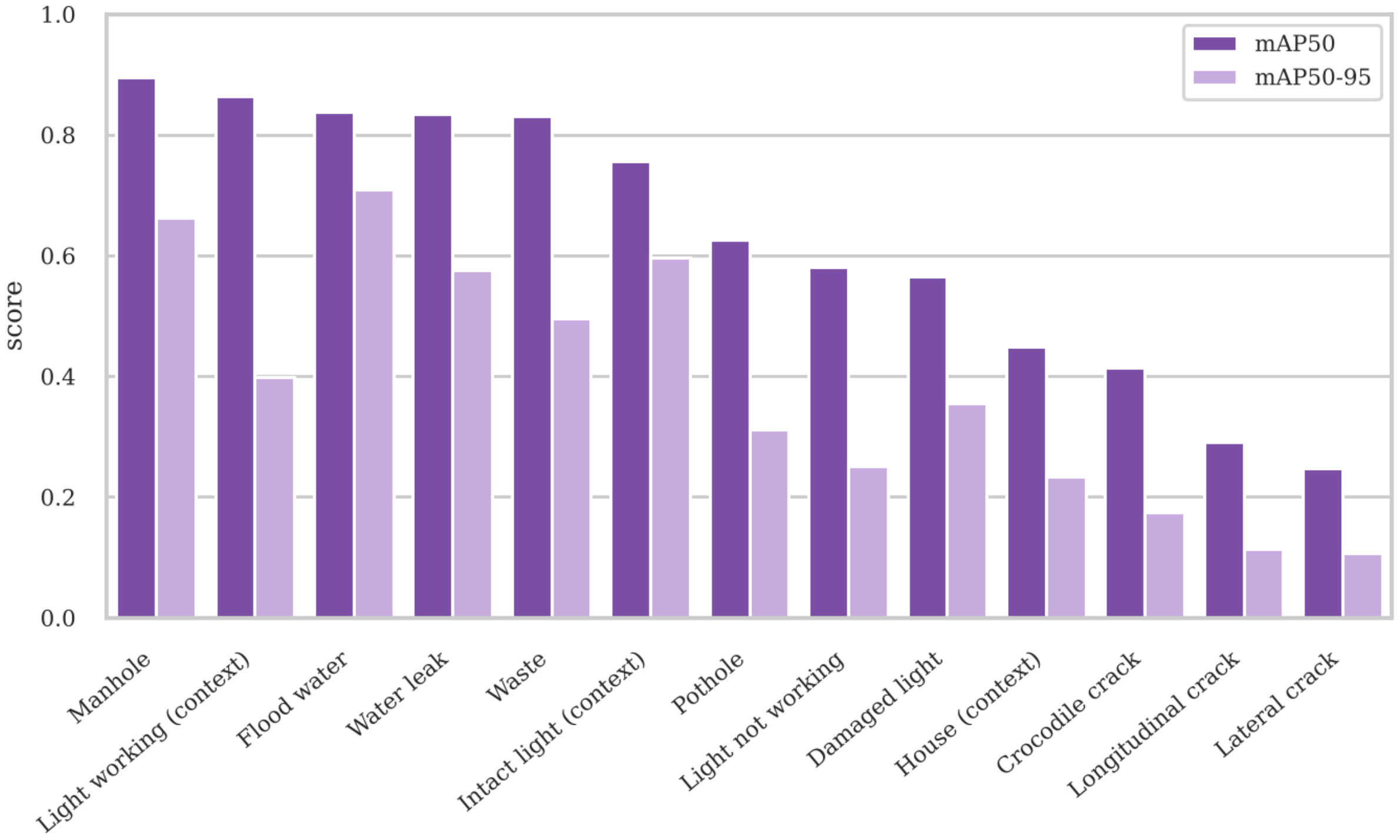

**Figure 7: mAP50 and mAP50-95 per class.** The gap between the two shows how loose the boxes are.

## 9.2 Precision–Recall and F1 Curves

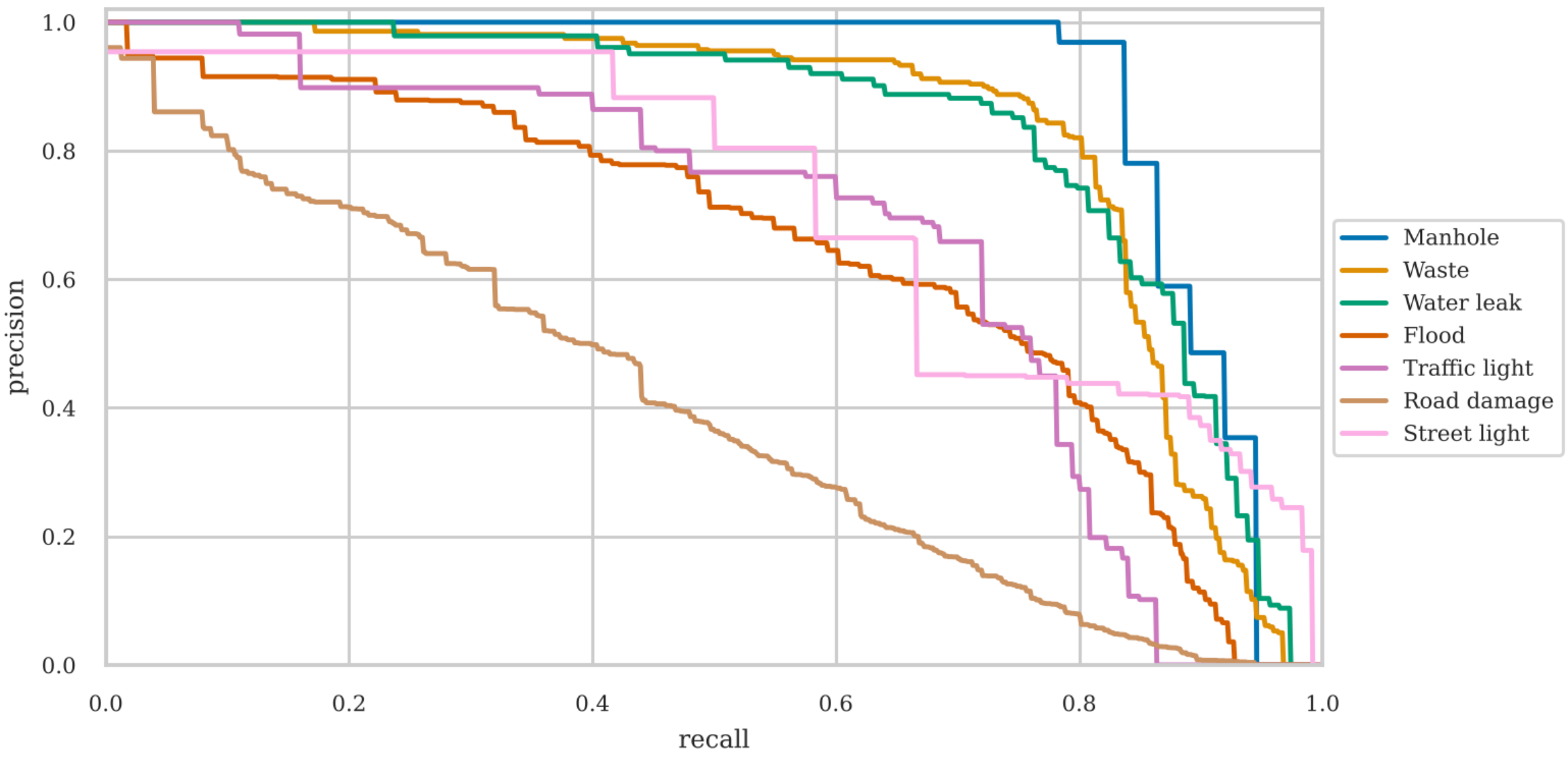

**Figure 8:** Average precision-recall curves for each class of detector.

Curves closer to the upper right are more desirable. The road damage curve declines very early, which means that ***there is no threshold that can provide both high precision and high recall***.

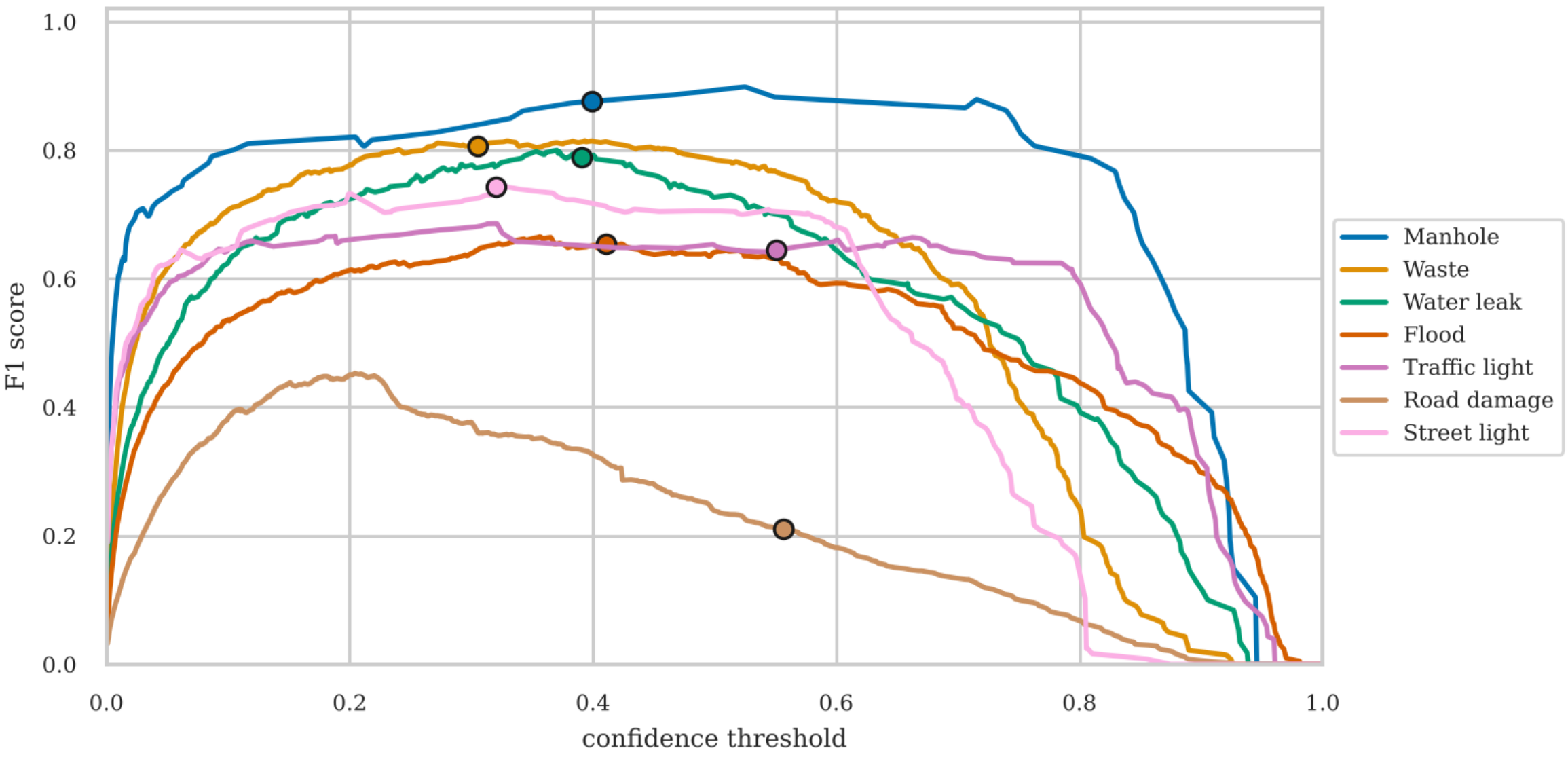

**Figure 9:** F1 value relative to confidence threshold. The dots indicate the green threshold of each detector.

The green threshold for manhole, waste and water leak detector is close to their F1 value. For road damage detector, the green threshold of 0.557 is further from the F1 value (0.2) resulting in a very low recall rate for green value.

## 9.3 Confusion Matrices

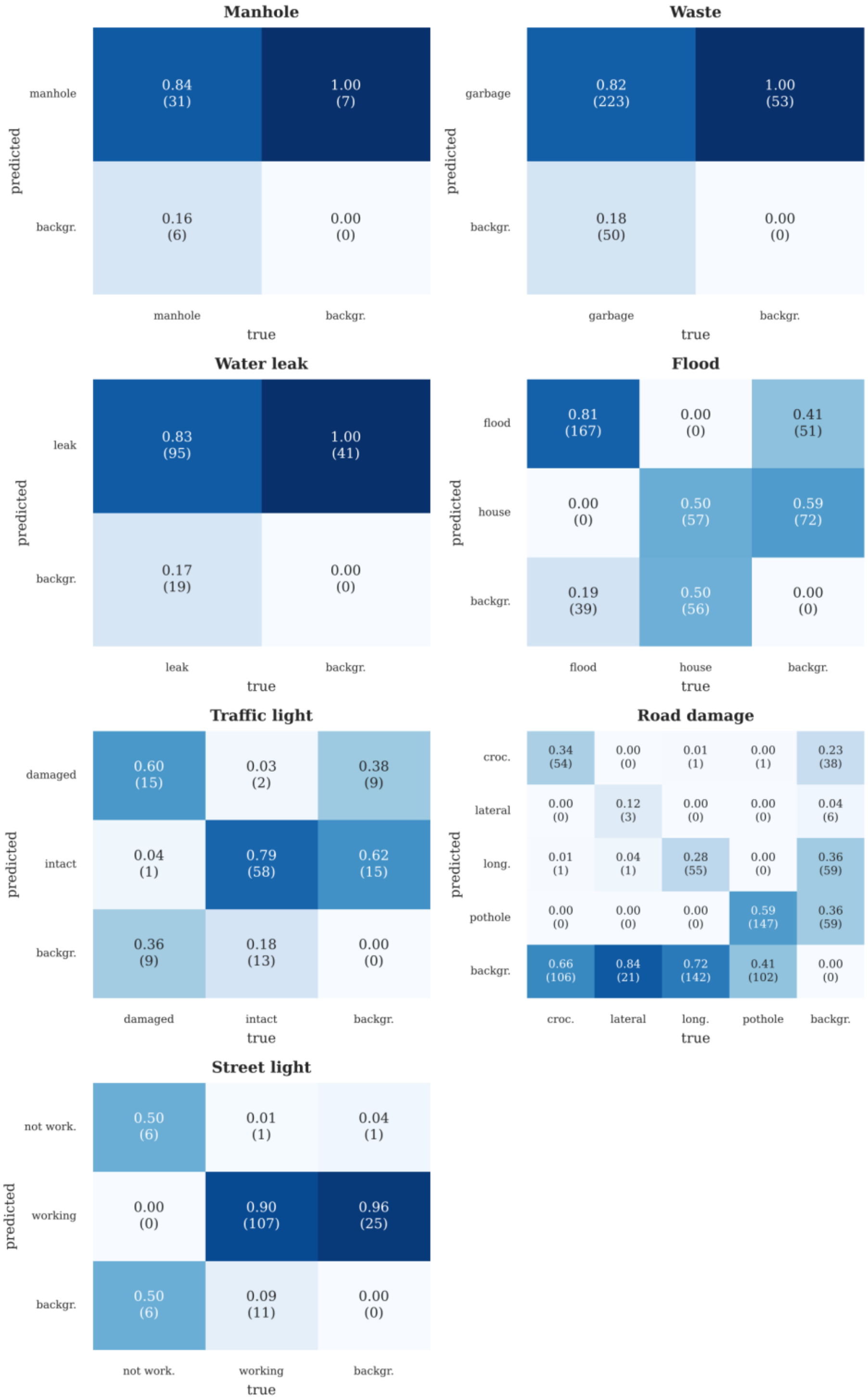

**Figure 10:** Confusion matrices at confidence 0.25 normalized by true class with number of samples in brackets. Columns are true labels and rows predictions with background meaning no object.

Most of the errors in prediction are misses, i.e. background, not between labels. For background, 66% to 84% of road damage cracks predictions are missed. Single class detectors will always show 1.00 for the background prediction because any false positive must be assigned to the class.

## 9.4 Box Plots of Confidence and Overlap

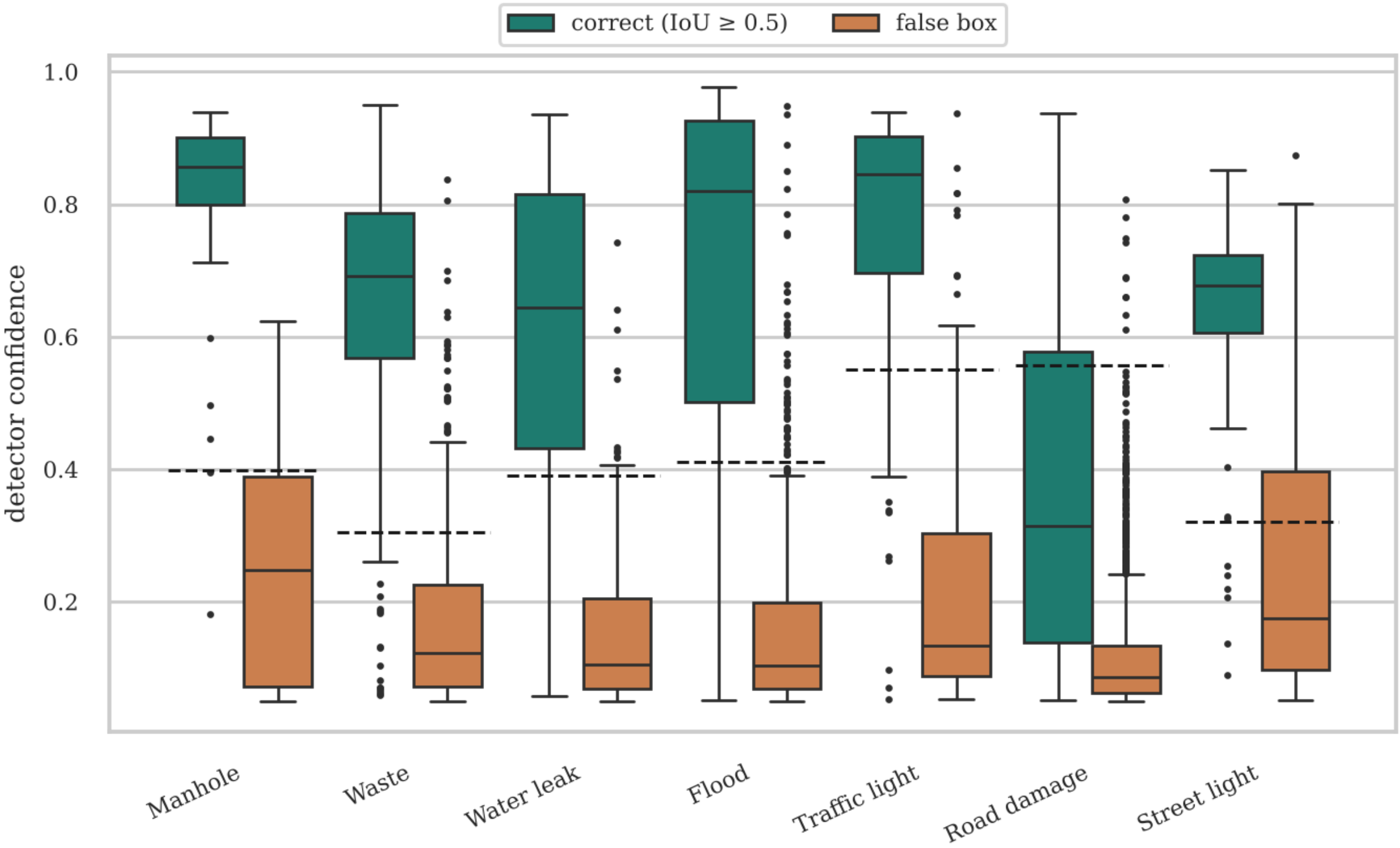

**Figure 11: Confidence of correct and false boxes** (all predictions with confidence at least 0.05). Dashed lines are the green limits.

**Table 12:** Box statistics behind the two box plots.

| Detector | TP | FP | Median conf. TP | Median conf. FP | Median IoU |
| --- | --- | --- | --- | --- | --- |
| Manhole | 32 | 20 | 0.86 | 0.25 | 0.90 |
| Waste | 232 | 272 | 0.69 | 0.12 | 0.83 |
| Water leak | 105 | 222 | 0.65 | 0.10 | 0.84 |
| Flood | 252 | 581 | 0.82 | 0.10 | 0.93 |
| Traffic light | 74 | 91 | 0.84 | 0.13 | 0.90 |
| Road damage | 421 | 1893 | 0.31 | 0.09 | 0.69 |
| Street light | 115 | 78 | 0.68 | 0.17 | 0.76 |

Correct boxes typically score higher than incorrect boxes with the exception of some detectors; hence green limits are effective. In the case of road damages correct boxes have median score of 0.31, which is below the threshold limit.

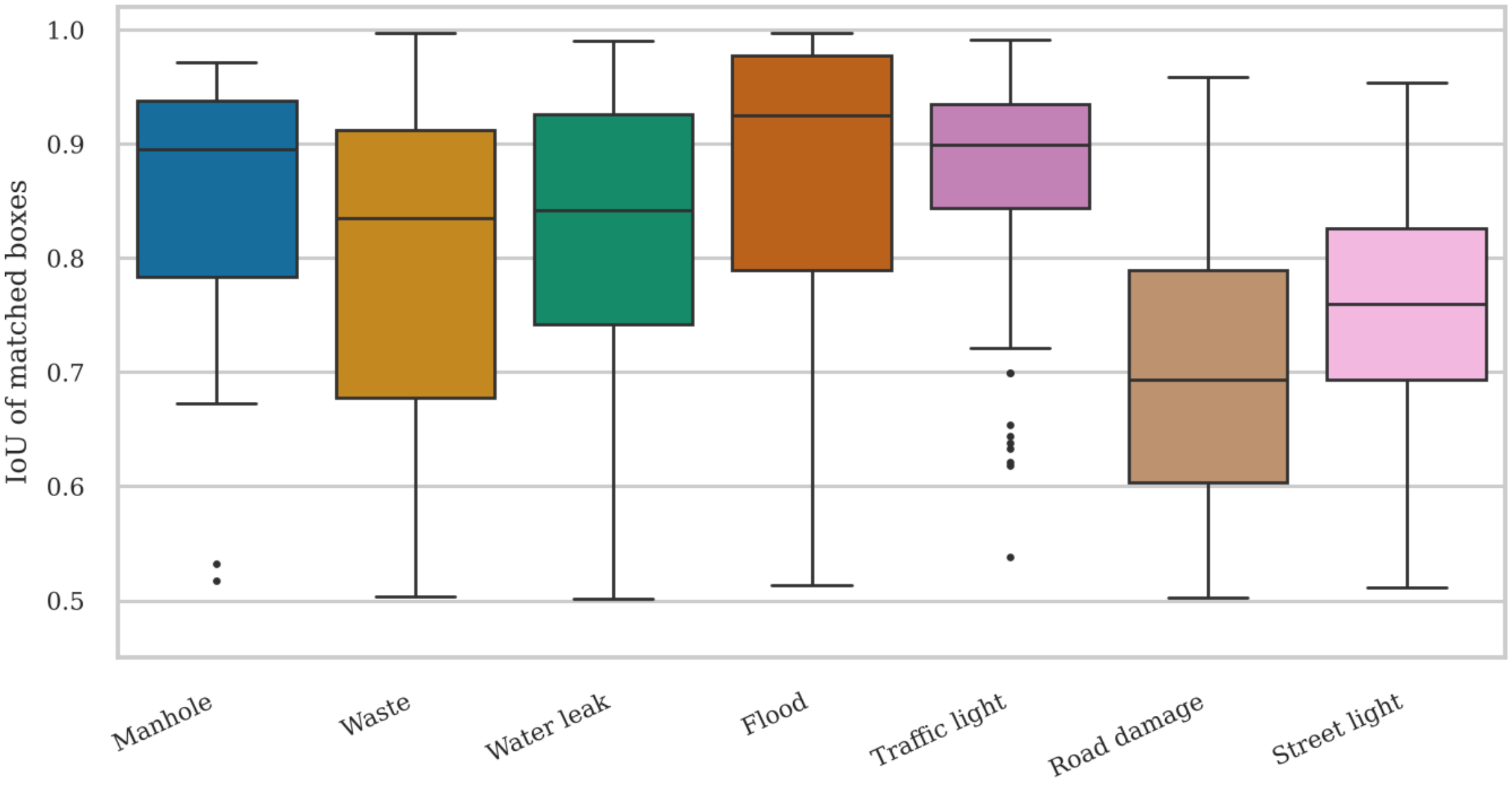

**Figure 12:** Box overlaps for flood, traffic and manhole boxes are close to the ground truth. Box overlaps for road damage are the lowest.

## 9.5 Calibrated Operating Points

**Table 13:** Green limit and behaviour at that limit.

| Category | Limit | Val P | Val R | Test P | Test R |
| --- | --- | --- | --- | --- | --- |
| Safety (manhole) | 0.399 | 0.851 | 0.824 | 0.917 | 0.838 |
| Water (leak) | 0.391 | 0.851 | 0.722 | 0.873 | 0.719 |
| Flooding | 0.411 | 0.851 | 0.761 | 0.865 | 0.786 |
| Road cracks | 0.557 | 0.878 | 0.049 | 0.862 | 0.065 |
| Waste | 0.305 | 0.850 | 0.860 | 0.824 | 0.788 |
| Traffic | 0.551 | 0.853 | 0.438 | 0.622 | 0.480 |
| Electricity | 0.320 | 0.857 | 0.500 | — | — |

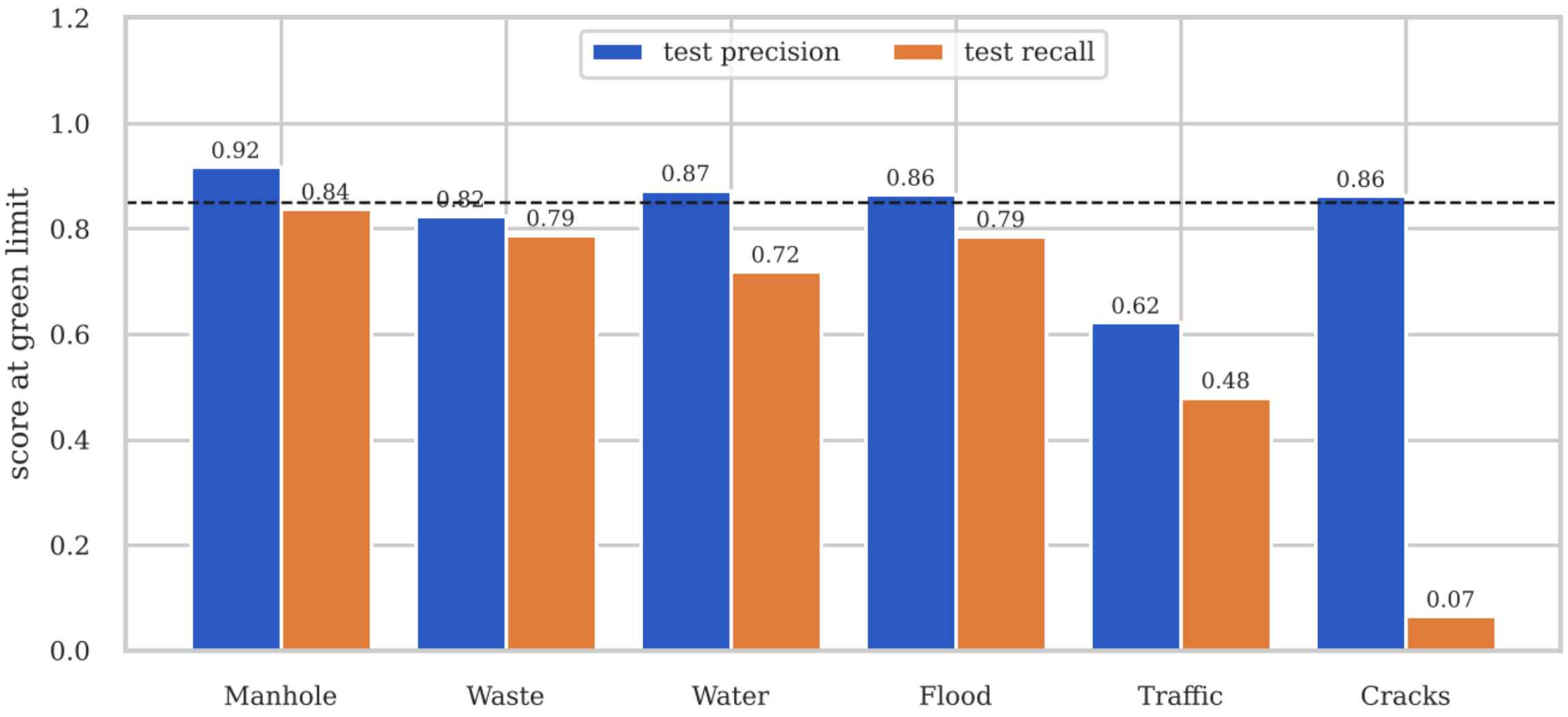

**Figure 13:** Precision and recall values achieved at the limit condition for green labels on the test set.

Manhole, water leak, flood and crack limits are preserved on test photos. **Precision** for waste is slightly lower, 0.824. Precision for traffic limit is quite low, 0.622, most likely due to very few examples of damaged lights on the validation set.

## 9.6 Detection Results on Test Images

The figures display bounding boxes, created by the deployed models on held-out images, equal to or above the threshold represented by the green line. For each detector, four images taken at equal intervals from images containing at least one correct detection have been selected. Therefore, they are examples of positive detections. The images are from **Roboflow Universe** datasets, described in Section 5.

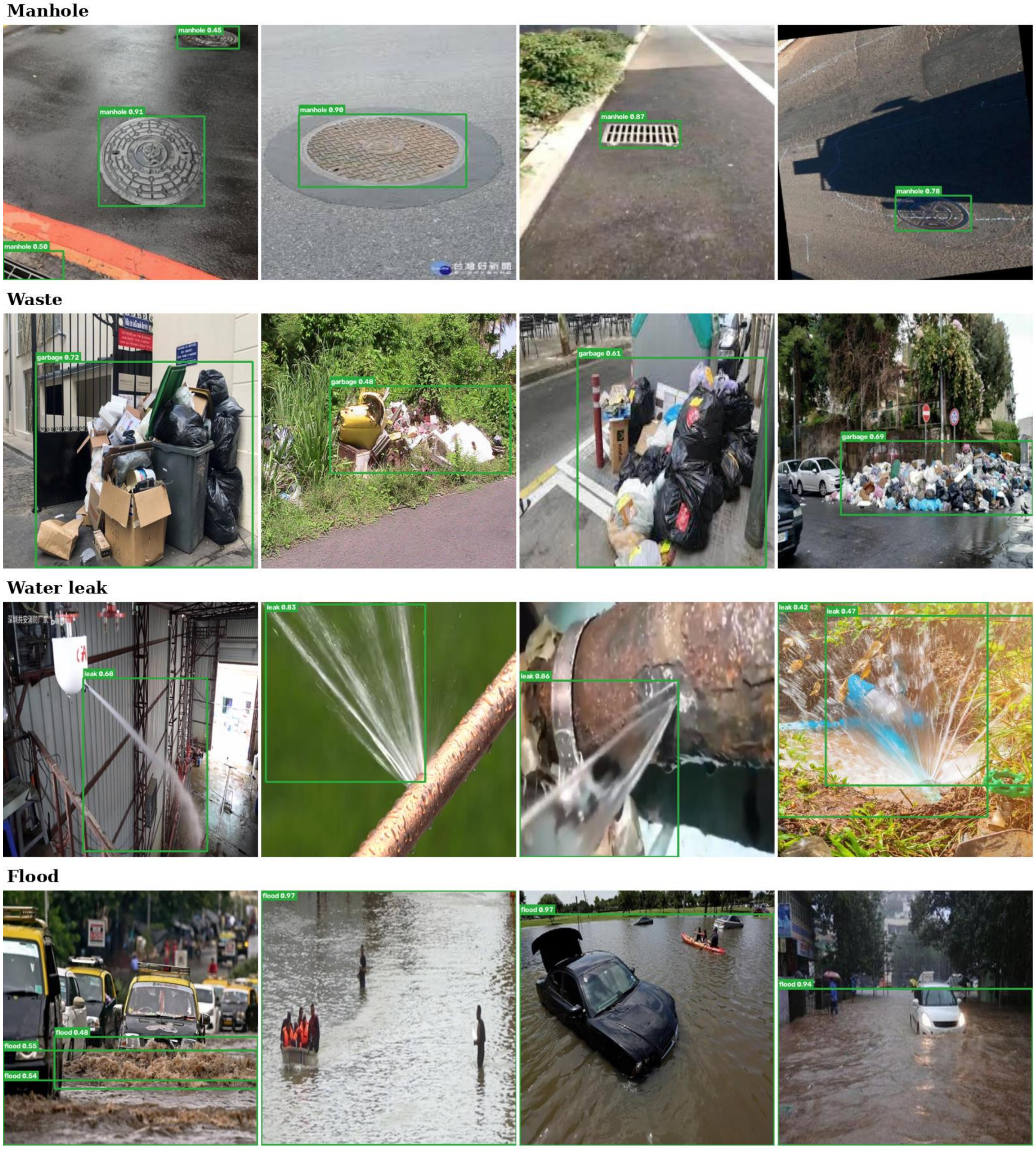

**Figure 14:** Manhole, waste, water leak and flood detections.

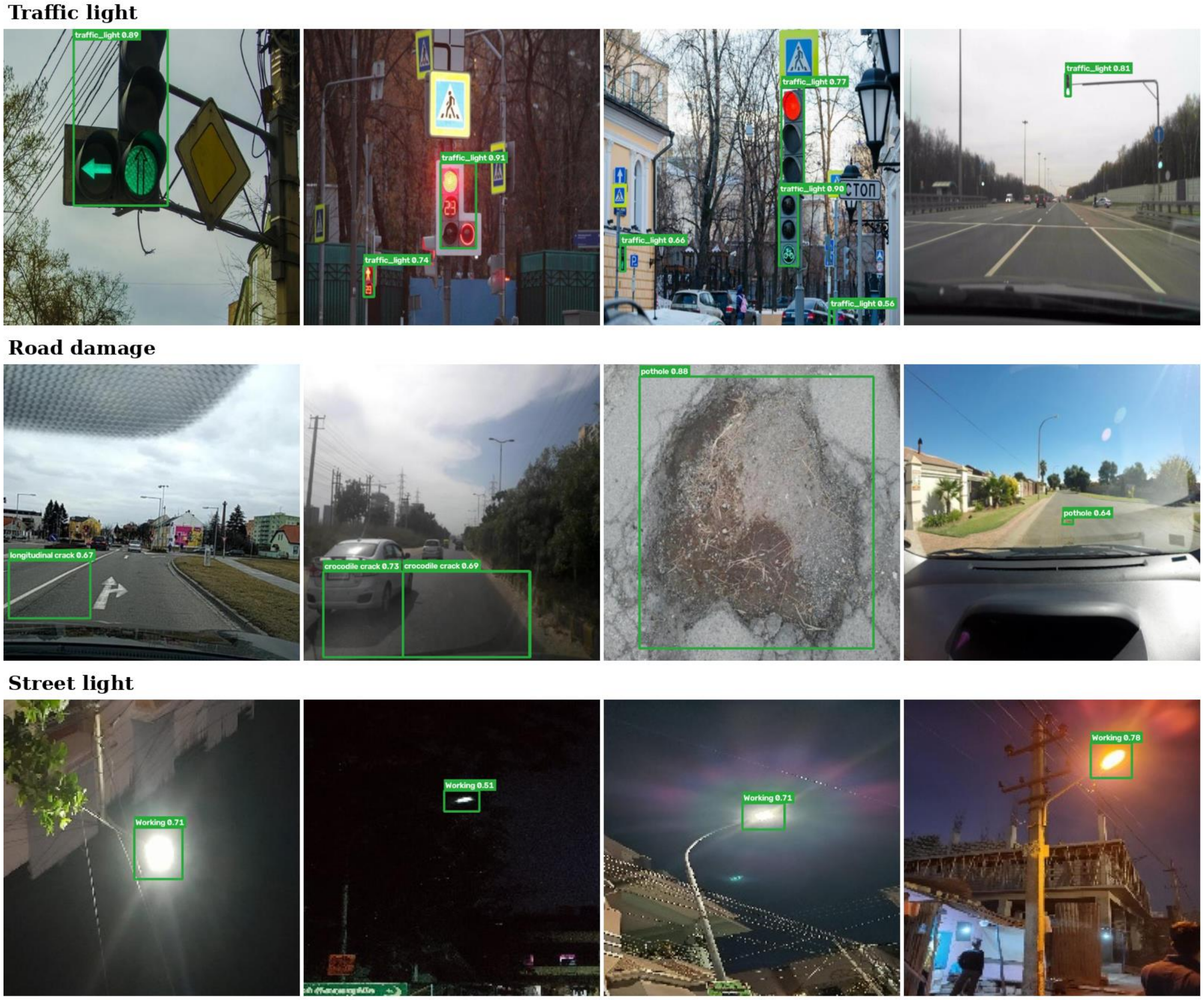

**Figure 15:** Traffic light, road damage and street light detections. Note, many of the images in the traffic light and street light examples contain correct bounding boxes on the corresponding lights which do not need repair.

## 9.7 Training Curves

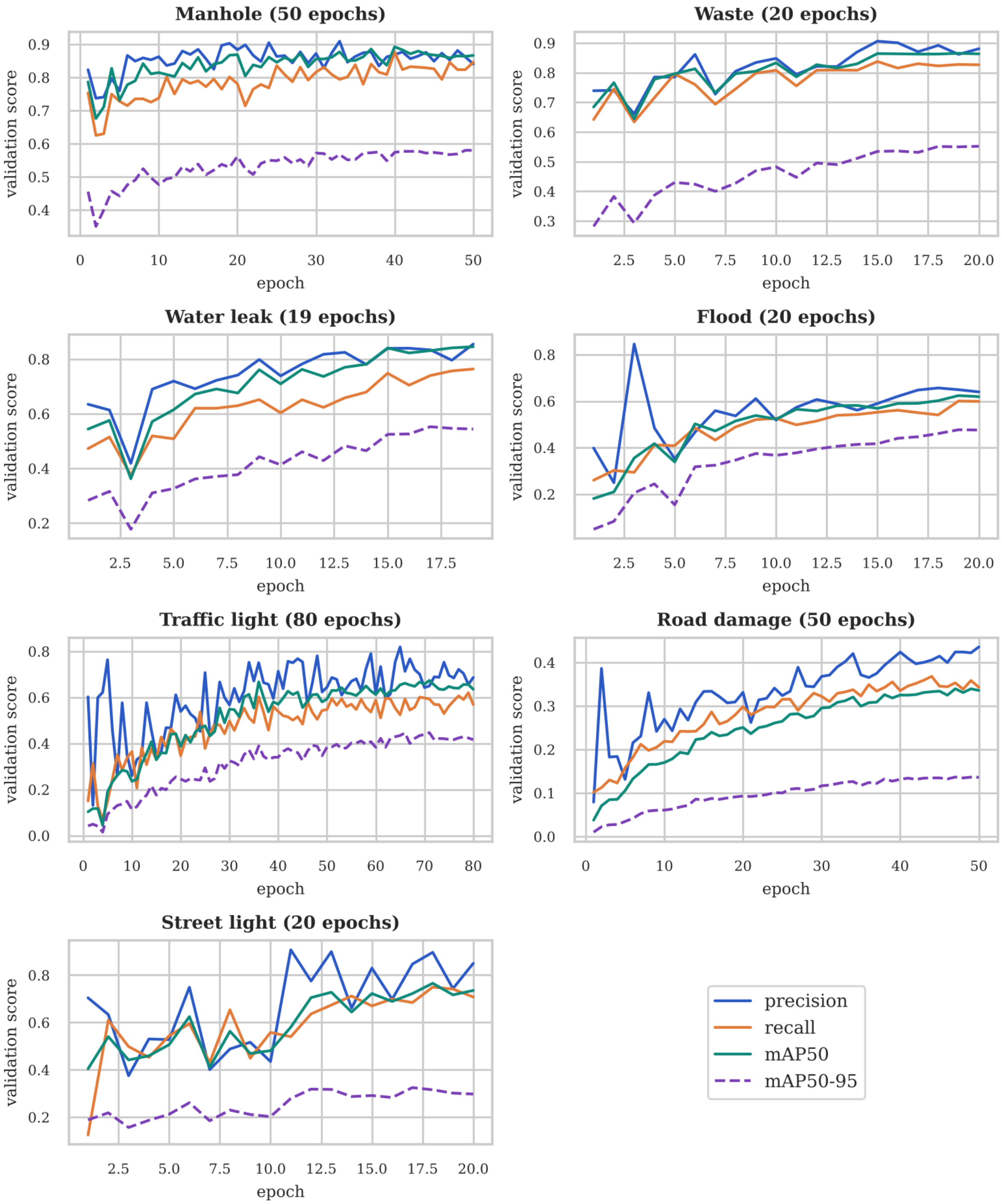

**Figure 16: Validation precision, recall, mAP50 and mAP50-95 per epoch** for the deployed training runs.

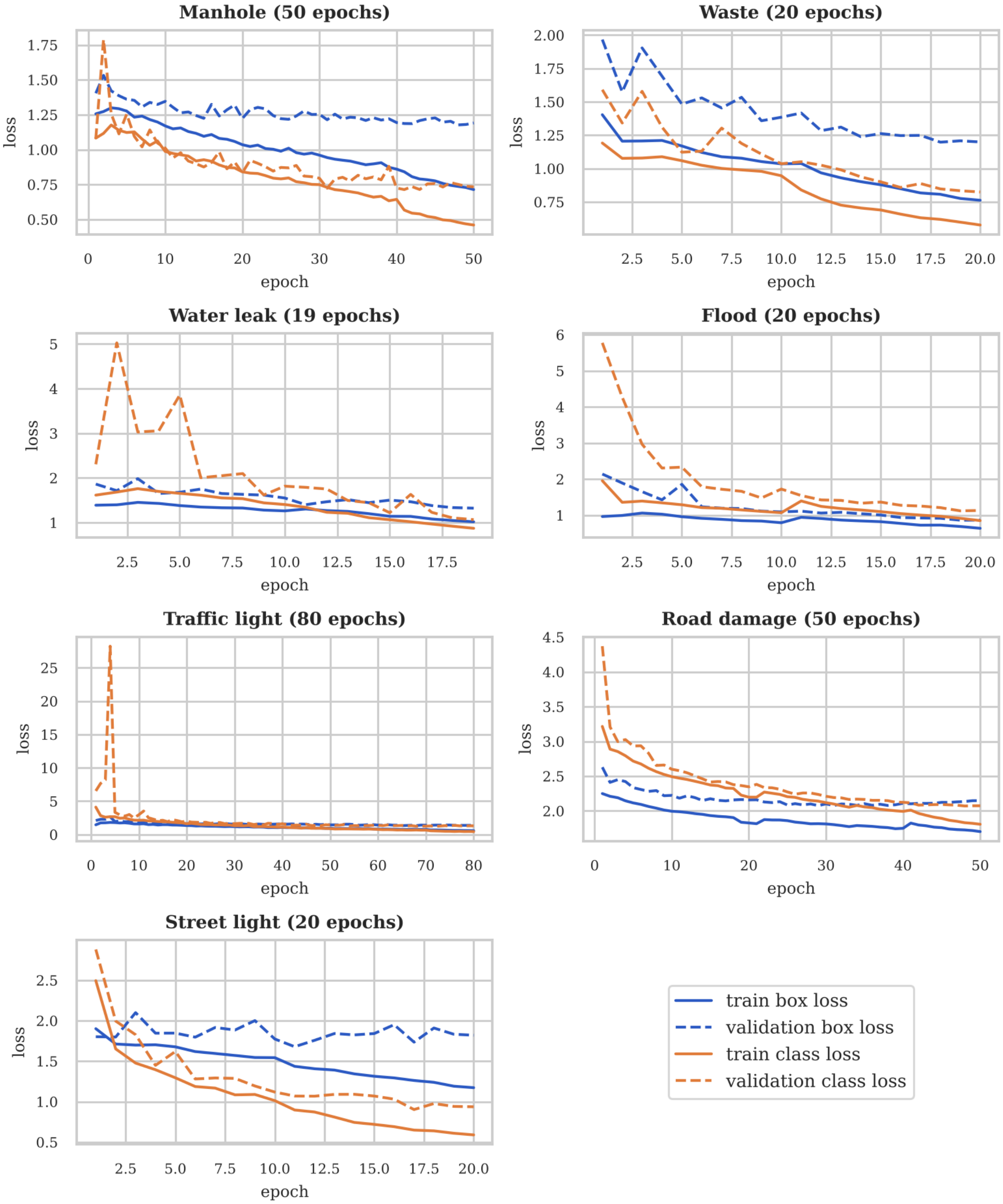

**Figure 17: Training and validation losses per epoch.**

Curves that are still rising at the last epoch, as for road damage and flood, suggest that longer training may help; this has not been tested.

## 9.8 Effect of Higher-Resolution Fine-Tuning

**Table 14:** Test scores before (320 px) and after (640 px) fine-tuning.

| Model | Precision | Recall | mAP50 | mAP50-95 |
|---|---|---|---|---|
| Manhole, 320 px | 0.872 | 0.784 | 0.822 | 0.667 |
| Manhole, 640 px | 0.955 | 0.838 | 0.895 | 0.661 |
| Waste, 320 px | 0.759 | 0.747 | 0.772 | 0.475 |
| Waste, 640 px | 0.856 | 0.766 | 0.830 | 0.496 |

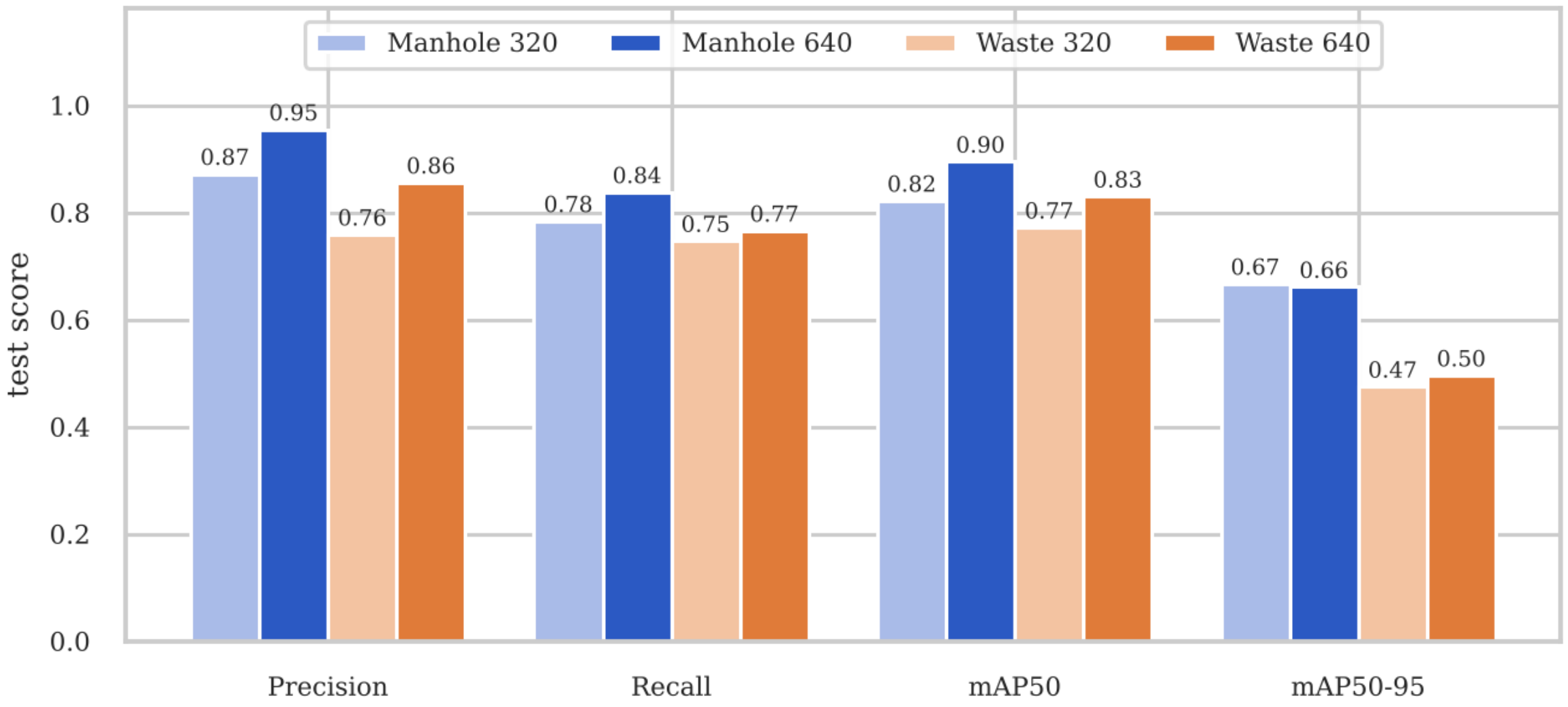

**Figure 18: Effect of fine-tuning** on the manhole and waste detectors.

## 9.9 Comparison of Detector Families

**Table 15:** Manhole test split (27 photos, 30 epochs).

| Model | P | R | mAP50 | mAP50-95 | ms/image |
|---|---|---|---|---|---|
| YOLOv8s | 0.926 | 0.784 | 0.875 | 0.673 | 21.1 |
| YOLO11s | 0.954 | 0.811 | 0.875 | 0.656 | 19.9 |
| YOLOv12s | 0.855 | 0.799 | 0.848 | 0.640 | 26.1 |

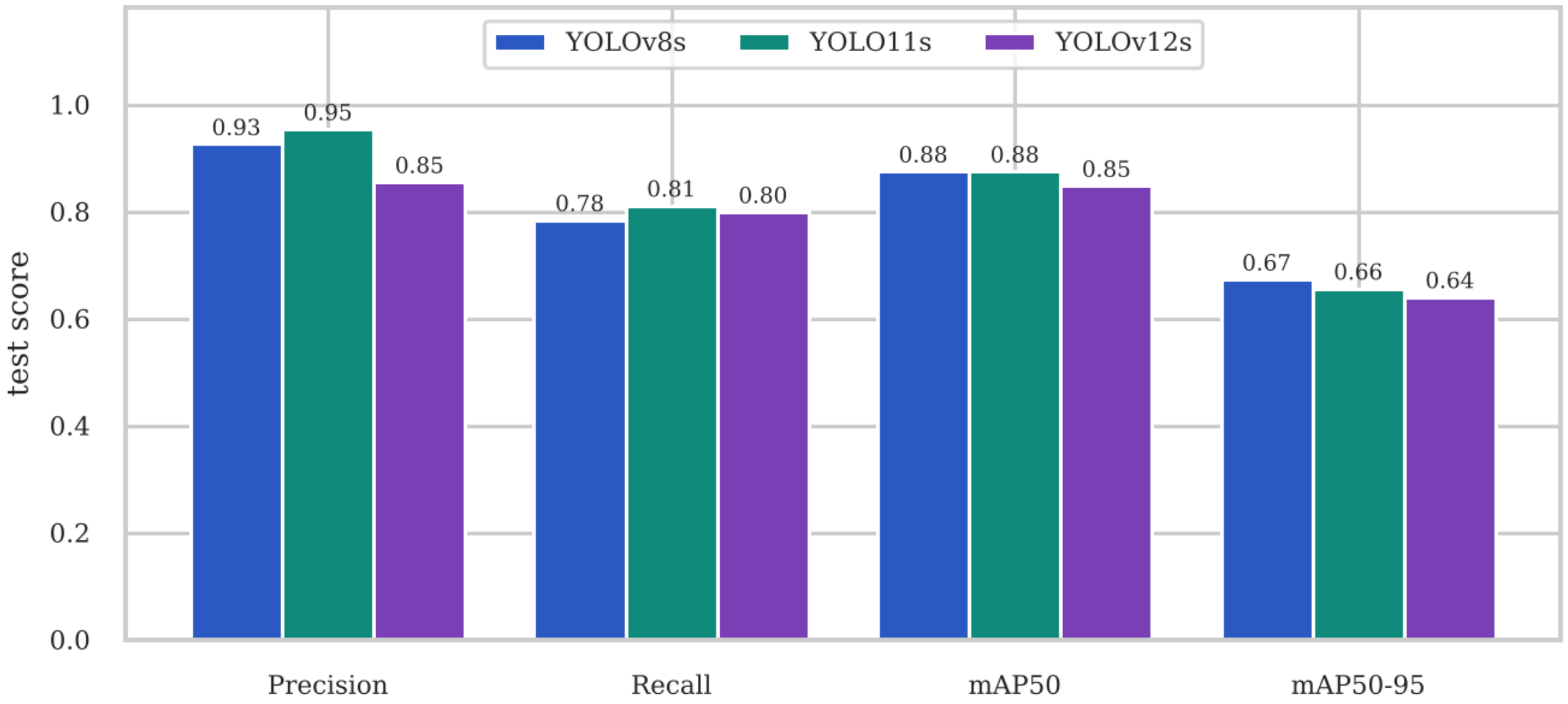

**Figure 19: Benchmark of three detector families.**

Only three of the planned runs finished. With 27 photos these differences are within noise and **no ranking is claimed**.

## 9.10 Scene Gate Alone Against Gate Plus Detector

**Table 16:** Verification on held-out photos (run before the 640-pixel fine-tuning).

| Category | n | CLIP P | CLIP R | CLIP F1 | Gate+det. P / R | F1 |
| --- | --- | --- | --- | --- | --- | --- |
| Waste | 258 | 0.959 | 0.996 | 0.977 | 1.000 / 0.932 | 0.965 |
| Water | 142 | 0.732 | 1.000 | 0.846 | 1.000 / 0.875 | 0.933 |

With the detector included, ***there were no false accepts in these two tests***. ***There was a drop in recall***, however. No system has both 100% recall and 100% precision. On the five fabricated duplicates, exact hashing successfully detected 3, and **SHA-256** with **D-Hash** identified all 5.

## 9.11 Same-Spot Matching

**Table 17:** RANSAC inliers, 40 same-source and 40 different pairs per category.

| Pairs | Min | P10 | Median | P90 | Max | n |
| --- | --- | --- | --- | --- | --- | --- |
| Manhole, same | 5 | 13 | 49.5 | 1279 | 1417 | 40 |
| Manhole, different | 0 | 0 | 4 | 7 | 19 | 40 |
| Waste, same | 4 | 5 | 18 | 1078 | 1174 | 40 |
| Waste, different | 0 | 0 | 4 | 6 | 14 | 40 |

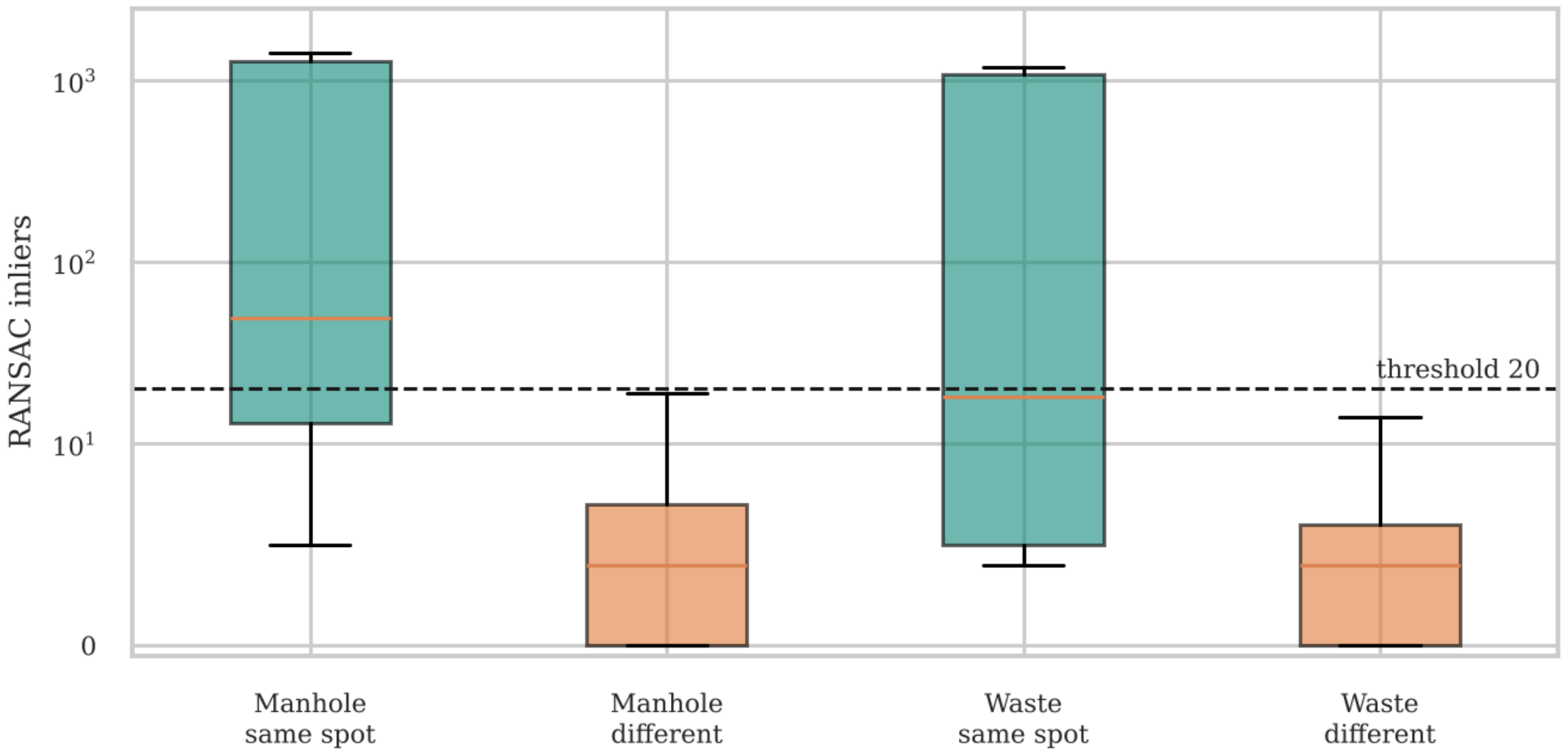

**Figure 20:** Inlier box plot. Boxes represent 10th to 90th percentile, line is median and whiskers extend to extremes.

A value of 20 was also used to determine same-source pairs, so ***zero false matches is not an independent measure of performance***. A same source pair is two separate augmented versions of the same photo of another individual. Many true matches are found with distance less than 20, the median value for true matches is 18. Failed matches are reported as “Could not compare” instead of “different”.

## 9.12 Scope Screening

**Table 18:** Scope decisions when the reporter declares public, with no map and no text.

| Photos | n | Eligible | Out of scope | Review |
| --- | --- | --- | --- | --- |
| Bathroom | 40 | 0 | 33 | 7 |
| Kitchen | 40 | 0 | 27 | 13 |
| Bedroom / living room | 30 | 0 | 19 | 11 |
| Road | 40 | 37 | 0 | 3 |
| Garbage | 40 | 38 | 0 | 2 |
| Flood | 40 | 40 | 0 | 0 |
| Traffic light | 40 | 38 | 0 | 2 |
| Street light | 40 | 27 | 0 | 13 |
| Water-leak close-ups | 40 | 0 | 0 | 40 |

## Interpretation of Same-Spot Matching Results

The same source image pairs were produced from augmented versions of a single photograph. The purpose of this test was to check if SIFT keypoint matching along with RANSAC could find matches of visual features. For this test, 20 was set as the inlier threshold. Successful match was also based on this threshold. Thus, results should be evaluated with respect to the matching algorithm rather than real world location verification.

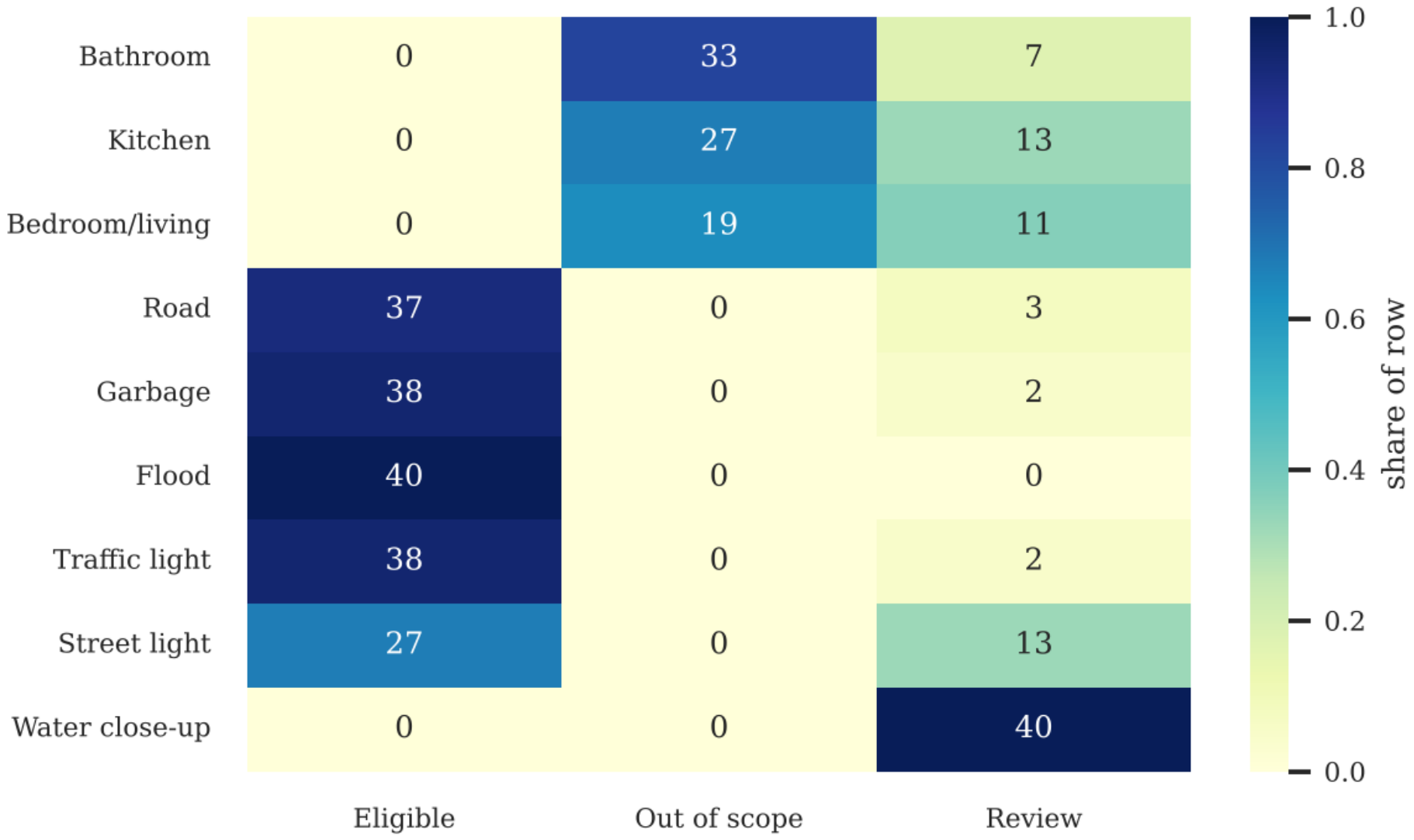

**Figure 21:** Scope choices as heat map with photo counts.

The 110 indoor photos were all excluded, and the 240 photos from the test sets were all included. Indoor photos, in this case, are photos of homes on COCO, which are not photos of homes in India. All water-leak close-up images were sent for manual review when map information was unavailable.

## 9.13 Ablation of Trust Signals

We removed one trust signal at a time, for 30 total cases (10 in each of the three trust signal types) while fixing real CLIP outputs and other inputs to their ideal values.

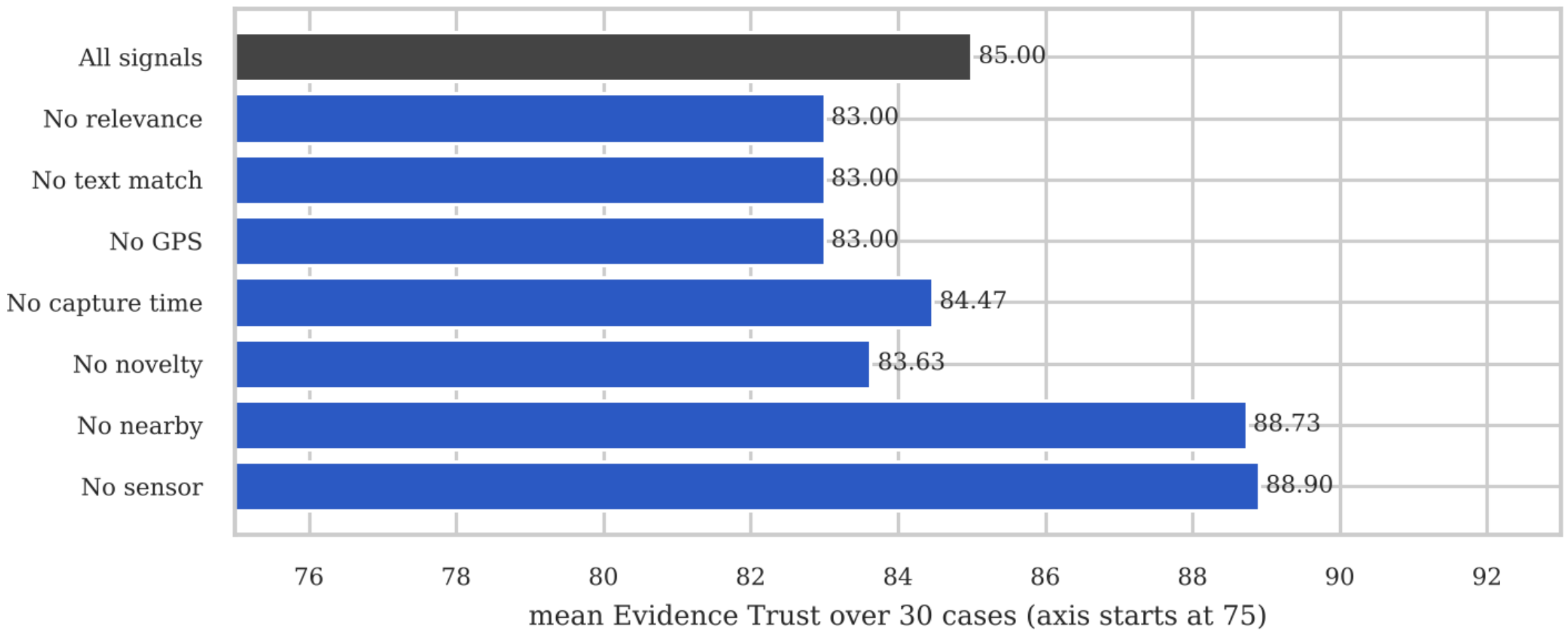

**Figure 22:** Leave-one-signal-out ablation. Verdict was unchanged in each run.

Unchanged verdicts on clean test inputs ***do not imply that trust signals are unnecessary***.

## 9.14 Automated Behaviour Tests and Runtime

Eighteen automatic tests of the follow up code used actual photographs, detectors, CLIP and **SIFT** to demonstrate that the reporter gets rejected when the following are presented: the same or a different resized version of the photograph, distant positions of the object, bad GPS position of the object. A second rendering of the object increases trust from 42 to 65. If the object is not the same, the report is not rejected. The worsening and improving test cases replace measured damage with values.

The following values are from the development logs on a laptop CPU running other jobs in the background: 180-216 ms per frame for the guard, 375-487 ms for the scene check before the text embeddings were cached and 73-224 ms for the detection. The server processes 1 frame at a time.

## 9.15 The Running Application

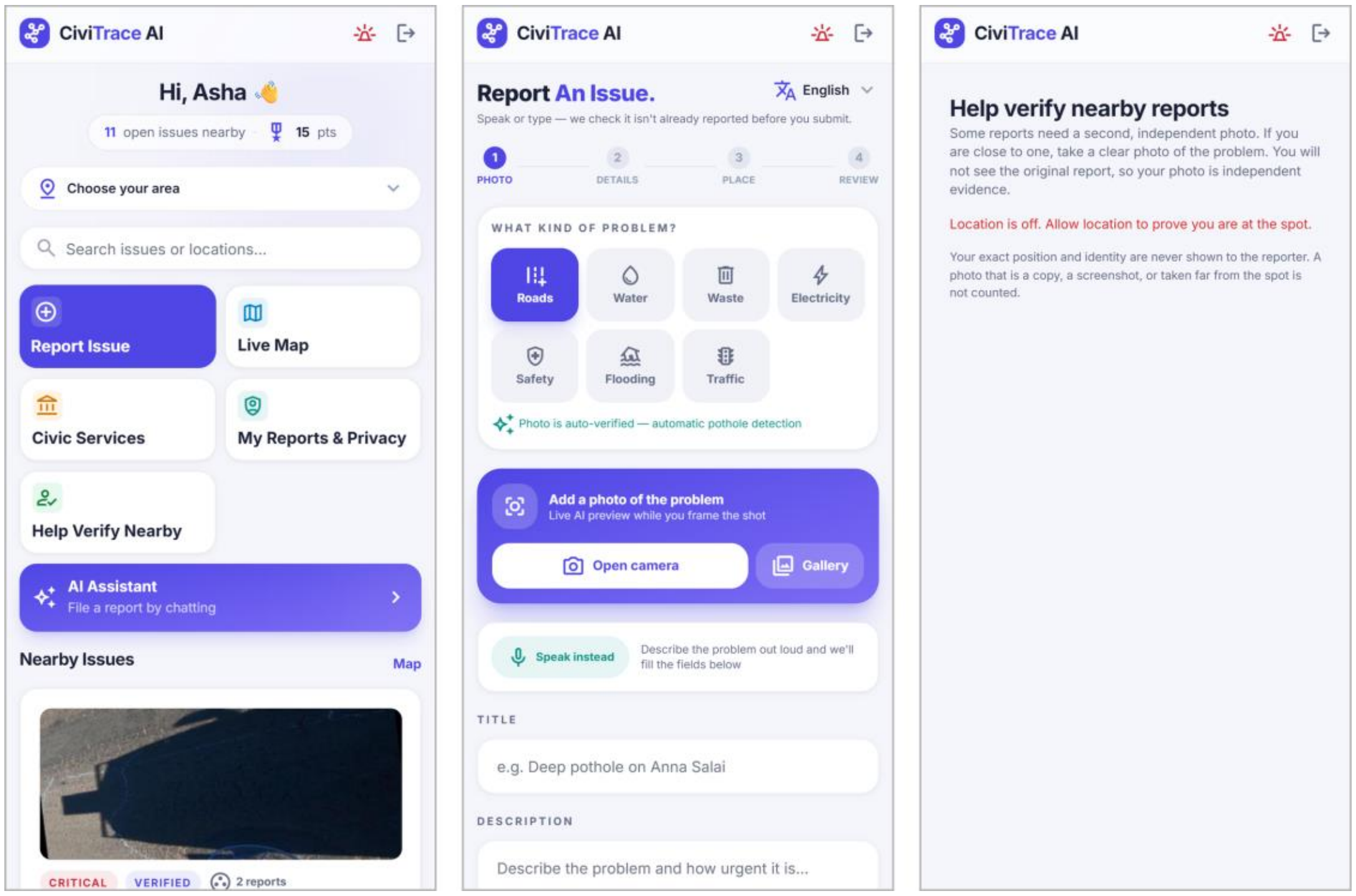

**Figure 23:** Citizen screens: home with Help Verify Nearby, guided reporting with live preview and voice input and nearby verification screens.

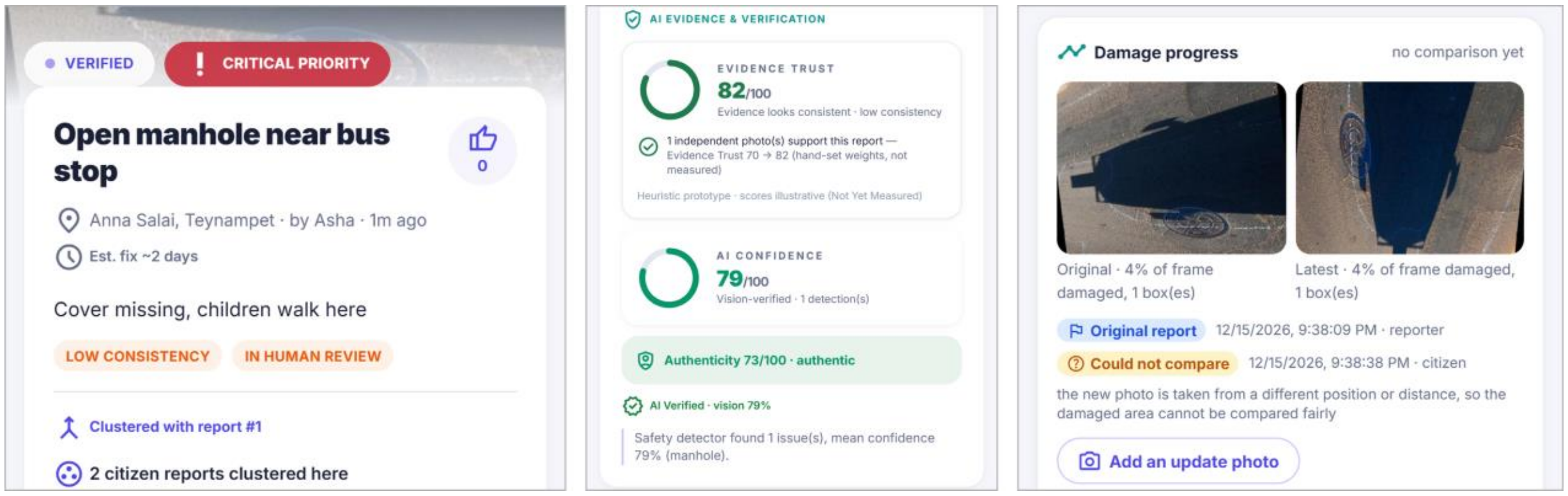

**Figure 24:** Examples of reports with confidence and trust being updated. A report is first generated with detector confidence 70, then updated to 82 after supporting photo is provided. Comparison with previous progress reports is declined due to different distance value.

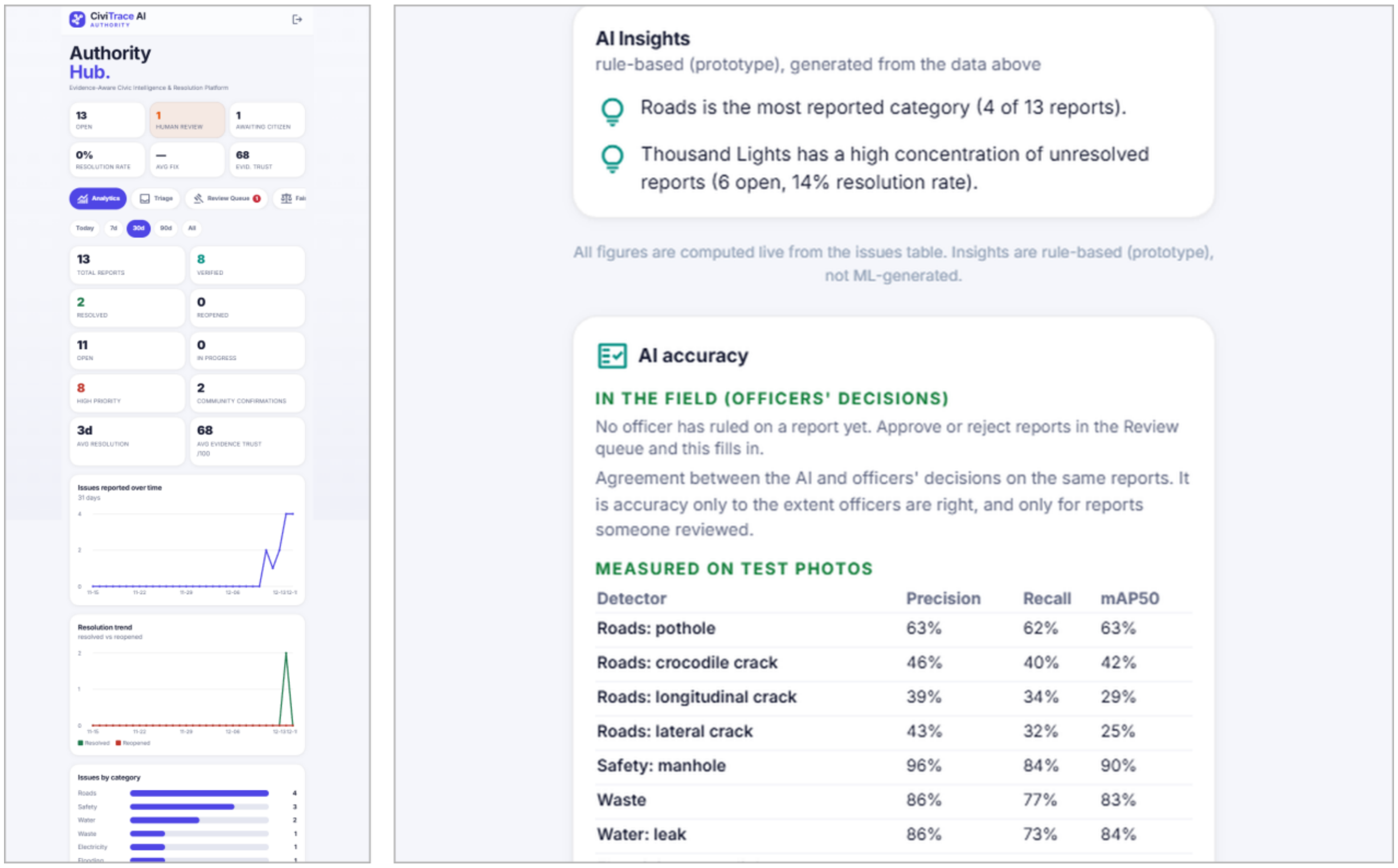

| Detector | Precision | Recall | mAP50 |
|---|---|---|---|
| Roads: pothole | 63% | 62% | 63% |
| Roads: crocodile crack | 46% | 40% | 42% |
| Roads: longitudinal crack | 39% | 34% | 29% |
| Roads: lateral crack | 43% | 32% | 25% |
| Safety: manhole | 96% | 84% | 90% |
| Waste | 86% | 77% | 83% |
| Water: leak | 86% | 73% | 84% |

**Figure 25:** Authority screens displaying 13 demo reports (not field data). Shown are the live overview screen and the accuracy screen.

**Water leak detection.** The detector was evaluated on a held-out test split of 142 photographs from a public leak dataset. These photographs were not used for training. The deployed model achieved a **precision of 0.857, a recall of 0.736 and an mAP50 of 0.835**.

## 9.16 Mobile Application Demonstration

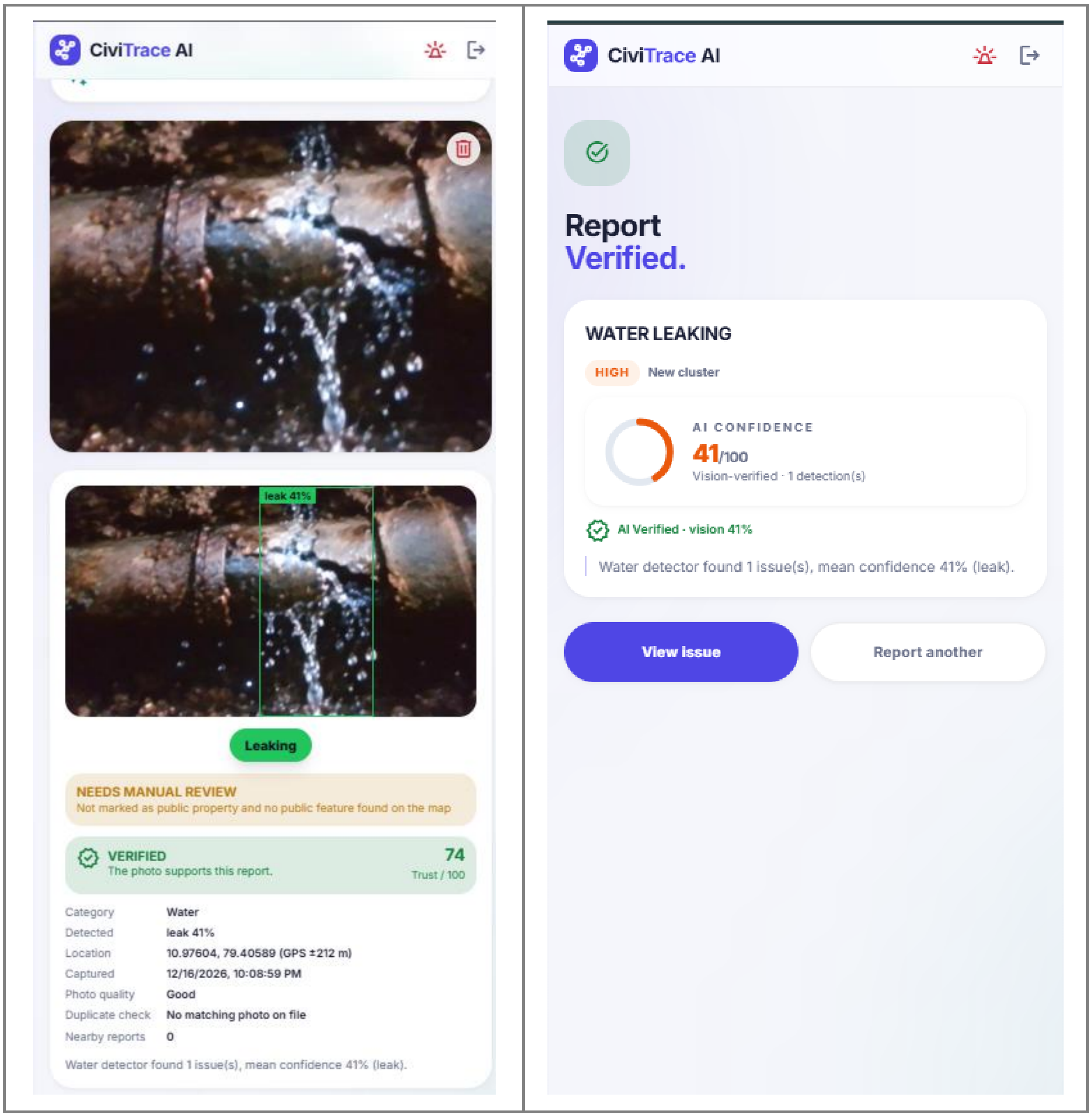

**Figure 26:** Mobile Application Demonstration.

The mobile application was tested on sample photographs of water leaks. On these photographs, the system was able to locate the water leaks and display model outputs of bounding box and category, along with confidence score, GPS information and **Evidence Trust score**. In the two examples shown above, the model predicted water leak with **confidence scores 41% and 49%, and evidence trust scores 74 and 76 out of 100**.

Additionally, manual review warnings are displayed when ownership of the public infrastructure shown in the photograph can’t be verified or when the scene represented in the photo appears to be of a private location. These examples are shown to explain the app’s evidence workflow.

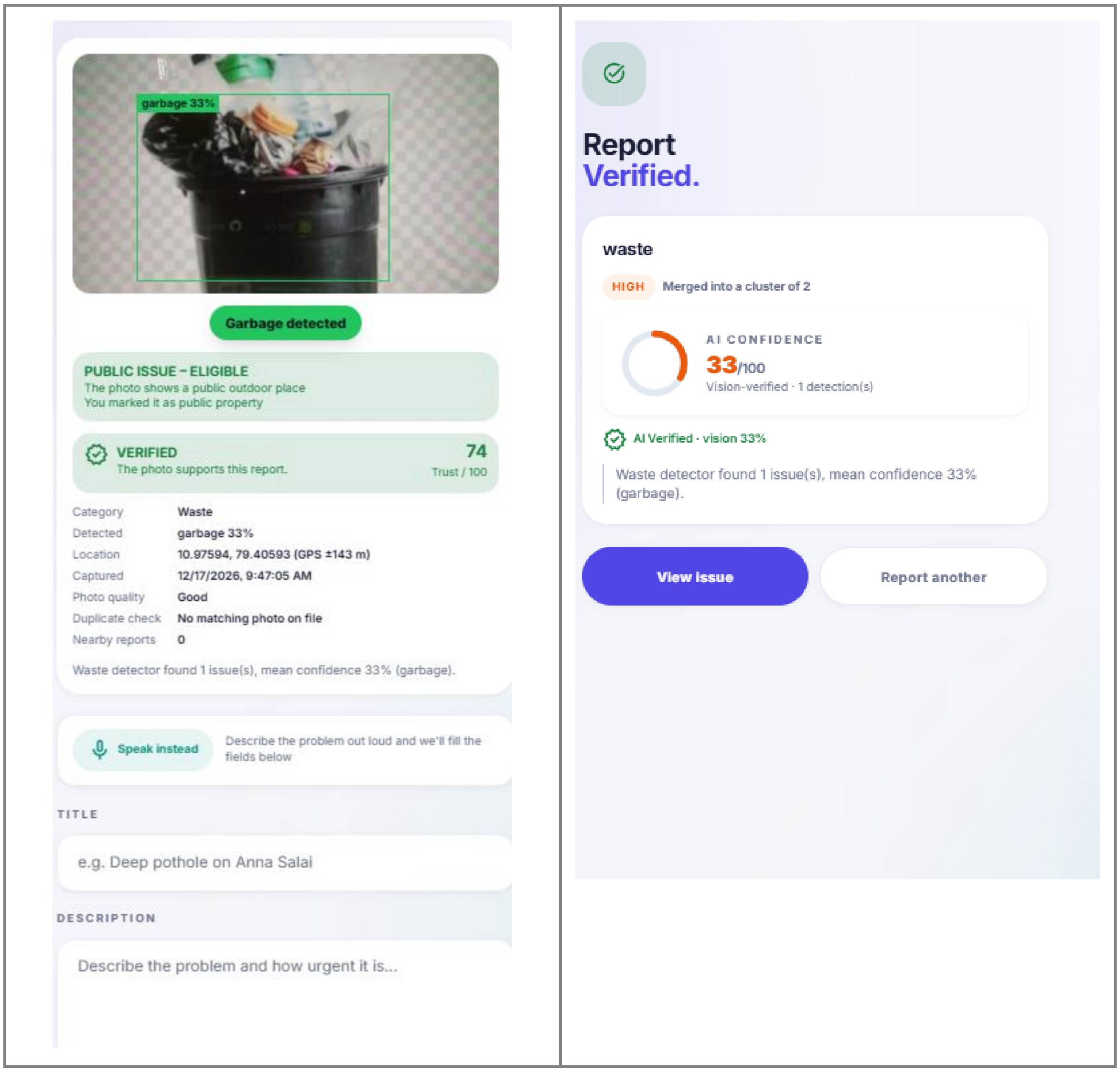

**Figure 27:** Waste Detection Demonstration.

The mobile application was tested on a photograph of a waste bin. In this example, the system successfully identified garbage on the photograph and produced the bounding box, category and confidence score, GPS and **Evidence Trust score** of the model’s prediction. In this case, **confidence score was 33% and evidence trust score 74** on a scale of 0 to 100. Upon submission, the report was marked as verified by vision, set to high priority, and merged into a cluster of 2 reports.

The scope check confirmed that the photo was public property as claimed by the user, and therefore a public issue as well, allowing for submission of the report. This photo demonstrates some of the steps in the report submission workflow in the app.

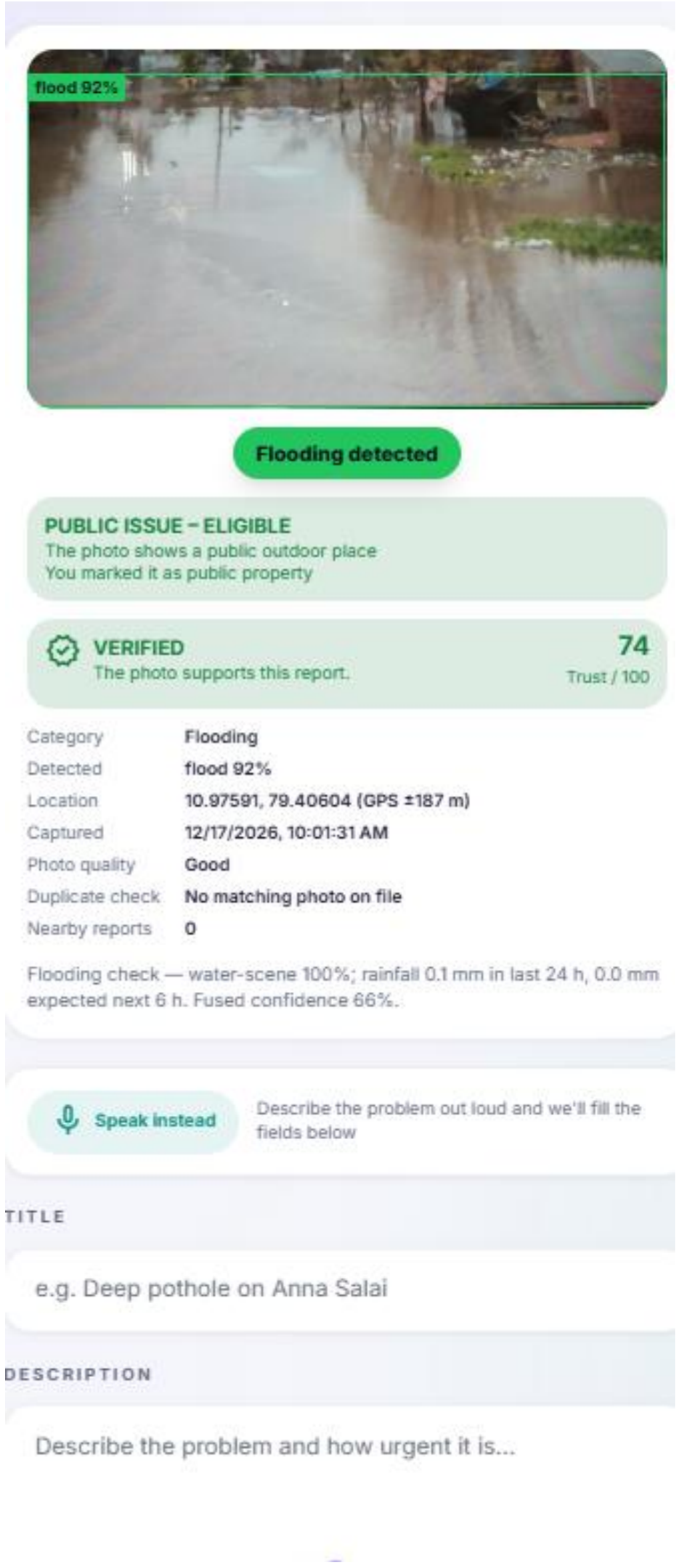

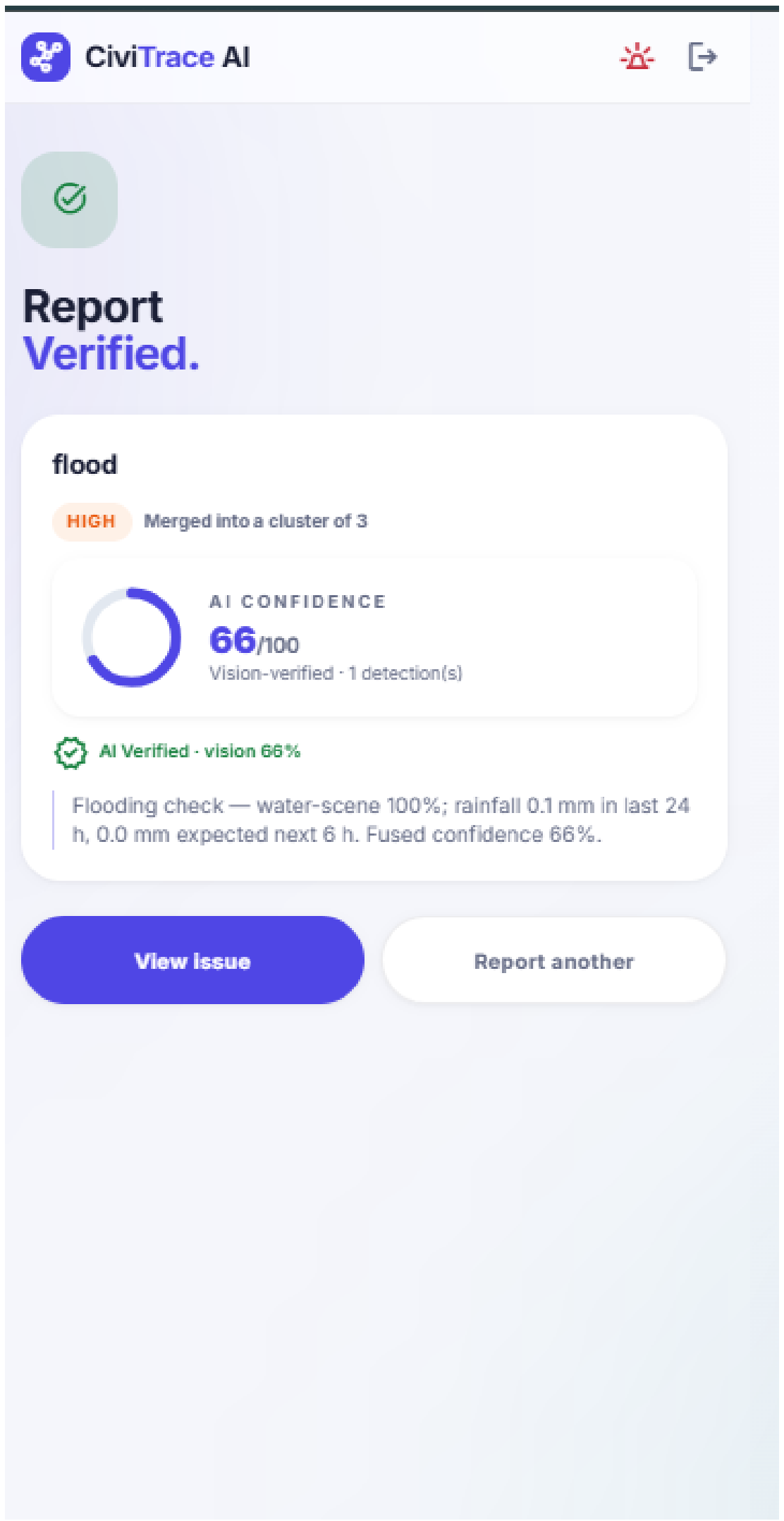

**Figure 28:** Flood Detection Demonstration.

The app was tested using a picture of a street that was flooded. The flood detector located the flooding on the picture with a 92% level of certainty and water on the street with a 100% level of certainty. According to weather reports, only 0.1 mm of rain had fallen in the previous 24 hours. Because of this, the **final score was 66 out of 100 and evidence trust level of 74 out of 100**. Because of the level of certainty that flooding had occurred, the report was labeled with high priority and combined into a cluster of 3 reports. This example is meant to illustrate how evidence is analyzed by the app.

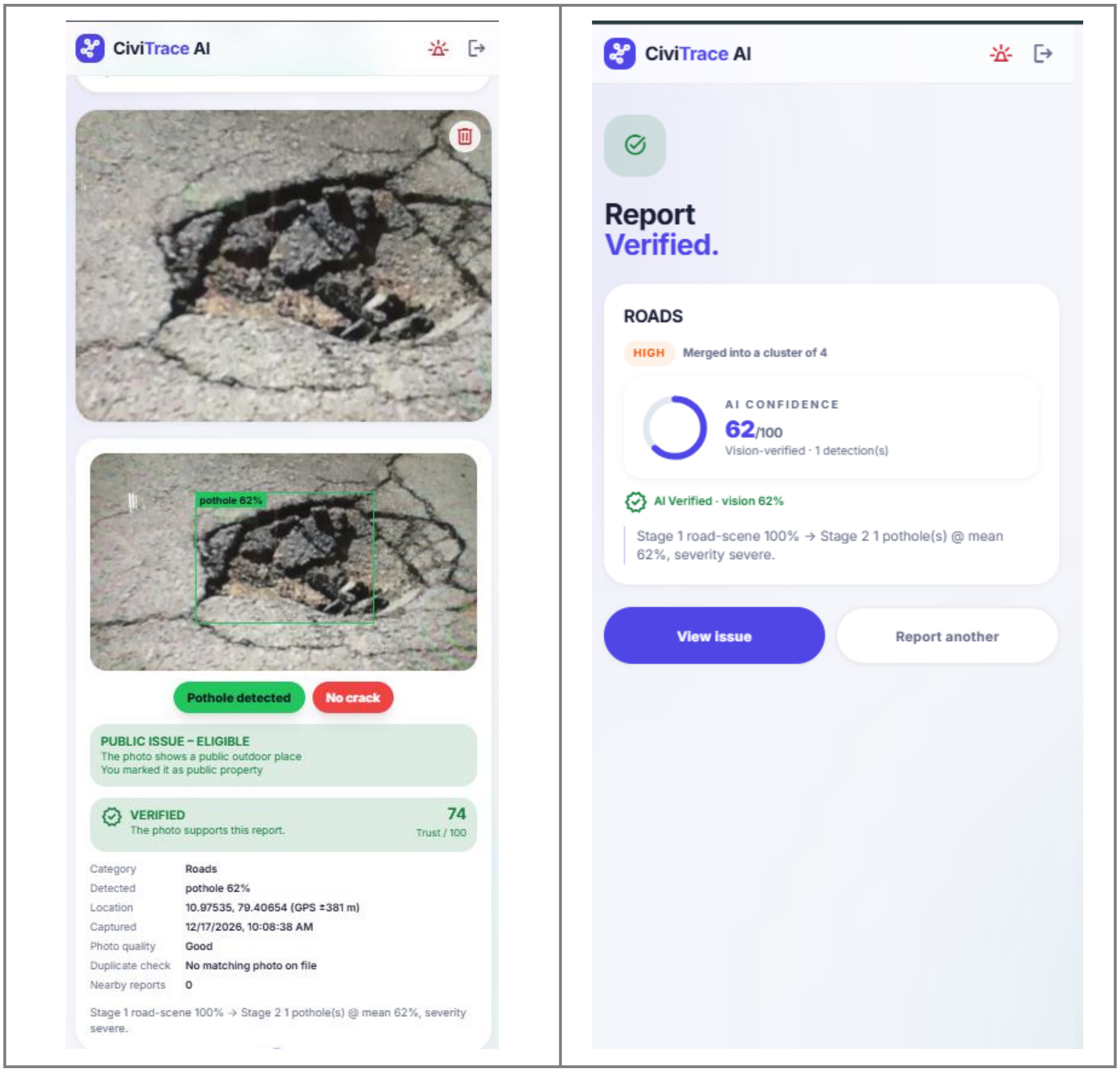

**Figure 29:** Roads (Pothole) Detection Demonstration.

The application was evaluated with a picture of a pothole in a road. First, the scene classification of the picture was assessed as being a road picture, with a confidence of 100%. Then, the pothole detection assessed the confidence of the bounding box as being 62%, and rated the damage level as severe. This report received an **evidence trust score of 74 out of 100**, and high priority, and was placed in a cluster of 4 reports by the system. This example illustrates the app’s workflow.

The accuracy of the pothole detector, as measured on a test set of 311 images, was: **precision 0.625, recall 0.616 and mAP50 0.627**.

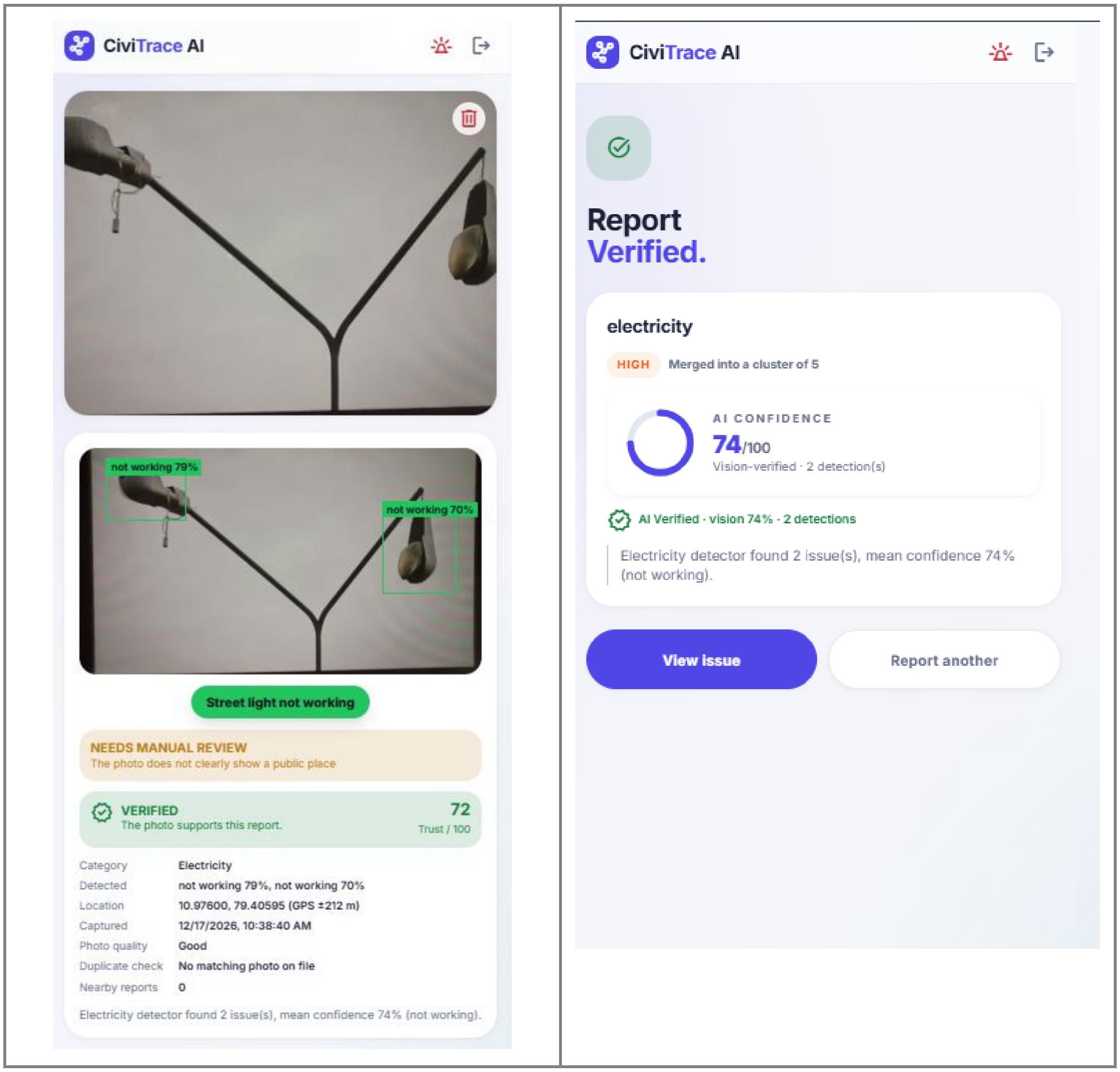

**Figure 30:** Street Light Detection Demonstration.

Testing of the application was performed using a sample photo of street lights. The detector detected two “not working” boxes, scoring **79% and 70% confidence scores** (averaging 74%). The evidence trust score on the report was **72/100**. This report was marked as needing manual review as the photo does not clearly show a public place. No other information was captured to indicate if this is in a public place. This report was merged into a cluster of 5. Measurement is based on validation mAP50 0.580, for this example of the app’s evidence workflow.

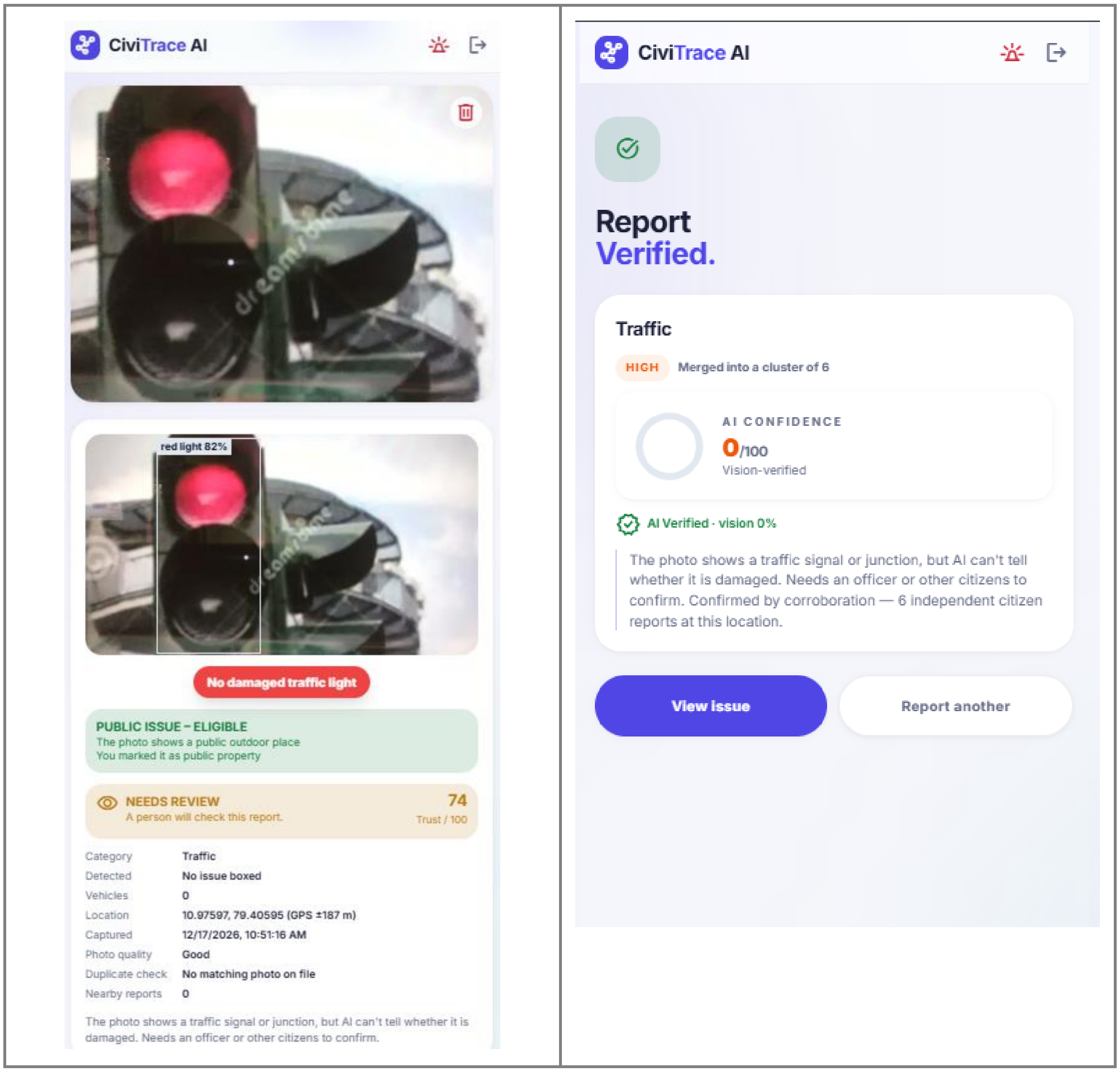

**Figure 31:** Traffic Signal Detection Demonstration**.**

An application was used to test a sample photo of a traffic signal. The detector successfully found the traffic signal (red light) at **confidence level 82%**. No damage was found to the traffic light; hence no issue was boxed. The scene check deemed the photo as public and outdoor. **Evidence Trust Score for this report was 74**. Since damage to the signal could not be ascertained by the system, it is categorized as ‘needs review’ to be confirmed by an officer/citizen. This is an example to show the app’s evidence workflow. It also shows the system does not incorrectly report damage on an undamaged traffic signal.

## 9.17 CIVIA Chatbot Intent Understanding

An evaluation was carried out to assess the ability of the CIVIA assistant to understand the user’s intent and choose the right course of action. Sixteen intents in total were used in this evaluation. Two development question sets were used in the evaluation. The first set of 42 questions had 8 off-topic questions. The second set had 60 questions with 10 being off-topic. All questions used in this evaluation were created during the process of development and do not represent actual user questions.

Four measures were used to evaluate intent-understanding capability: Correct Action Selection, Clarification Requests, Incorrect Action Selection, and Off-topic Rejection. Correct Action Selection refers to the assistant identifying the correct intent on the first attempt. Clarification Requests occur when the assistant must ask the user for additional details. Incorrect Action Selection occurs when the assistant performs the wrong action. Off-topic Rejection assesses the assistant’s capability to refuse questions that are out of scope.

**Table 19:** CIVIA Chatbot Intent-Understanding Evaluation

| Evaluation measure | Fresh set (42 questions) | Test set (60 questions) |
| --- | --- | --- |
| Correct action immediately | 67% | 68% |
| Clarification requested | 17% | 13% |
| Incorrect action | 17% | 18% |
| Off-topic rejection | 88% (7/8) | 100% (10/10) |

For the fresh set, the assistant took the correct action immediately for 67% of questions, while for the test set this happened for 68% of questions. For the remaining questions, clarification was asked for in 17% and 13% of questions respectively. 17% of actions in the fresh set were incorrect, as well as 18% in the test set. Therefore, while some requests are incorrect or not properly understood by the assistant, some are understood and some intents can be determined.

Off topic rejection results were positive. 7 out of 8 off topic questions in the fresh set were rejected by the assistant (88%). All 10 of the off topic questions in the test set were rejected (100%). However, as the evaluation was done on a small number of off topic examples, we cannot guarantee that the assistant would reject any unsupported request in a live system.

In general, results suggest some understanding of the user’s intent by the CIVIA assistant and routing of requests. The percentage of correct actions was very similar across both sets of questions, implying that the assistant’s behaviour, with the test conditions applied, is consistent. However, there is still some work to be done to minimize the number of incorrect actions, particularly in being able to distinguish between requests of a similar nature and when to ask the user for clarification. The questions used for this evaluation were developed by the project team and were not real user questions, hence ***these results should be viewed as preliminary*** and indicative of the current stage of development. In the future, real user questions of varying types, wording, with both correct and incorrect answers should be used for evaluation.

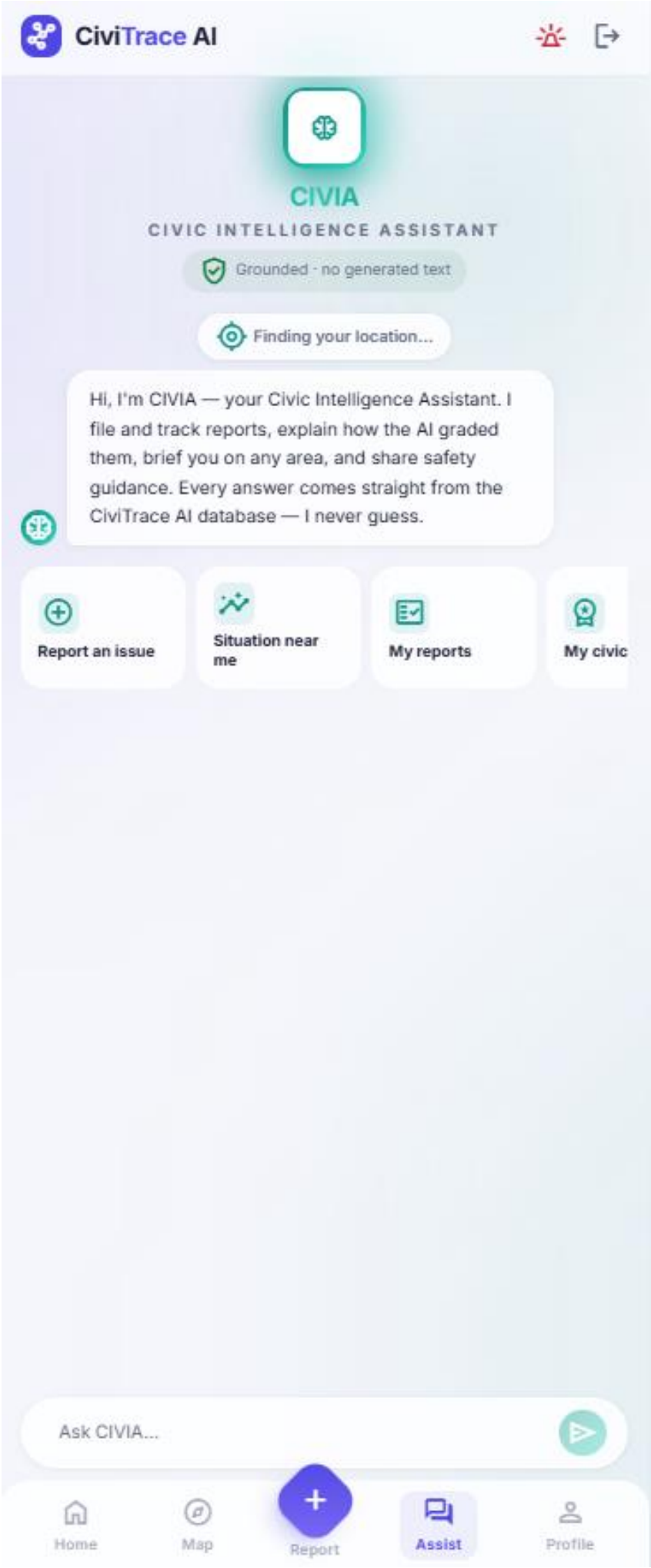

**Figure 32:** CIVIA assistant screen in the mobile application**.**

## 9.18 RAG Retrieval Performance

We evaluated the retrieval capability of the CIVIA assistant by having it search for and rank passages of interest given various queries. There were 20 queries, of which 15 were relevant, meaning that supporting passages existed in the document. The remaining 5 queries were unrelated, as there was no information relevant to those queries. Ranking capability, location of relevant passages and ability to reject unrelated queries were evaluated.

**Table 20:** RAG Retrieval Performance Evaluation

| Evaluation measure | Result |
| --- | --- |
| Correct passage ranked first | 87% (13/15) |
| Correct passage in the top three | 100% (15/15) |
| Mean Reciprocal Rank (MRR) | 0.93 |
| Unrelated queries returning no result | 100% (5/5) |

In 13 out of 15 queries (87%) the correct supporting passage was the highest ranked passage. Additionally, for all 15 queries the correct passage was within the top three retrieval results (100% top-three retrieval).

The average reciprocal rank of 0.93 further demonstrates the effectiveness of the passage ranking approach used.

No results were retrieved for any of the five irrelevant queries, illustrating the effectiveness of the retrieval rejection mechanism in preventing the return of unsupported passages in instances of unanswerable queries.

These results are promising; however, there are many limitations to the findings of this evaluation. Firstly, the evaluation used only a small set of queries developed during system development on a personal computer. Therefore, ***the results do not represent performance on more authentic user queries***. Additional evaluation is necessary using an independently developed set of user queries and valid sources of municipal information, in order to validate performance of the retrieval system on real questions users may have.

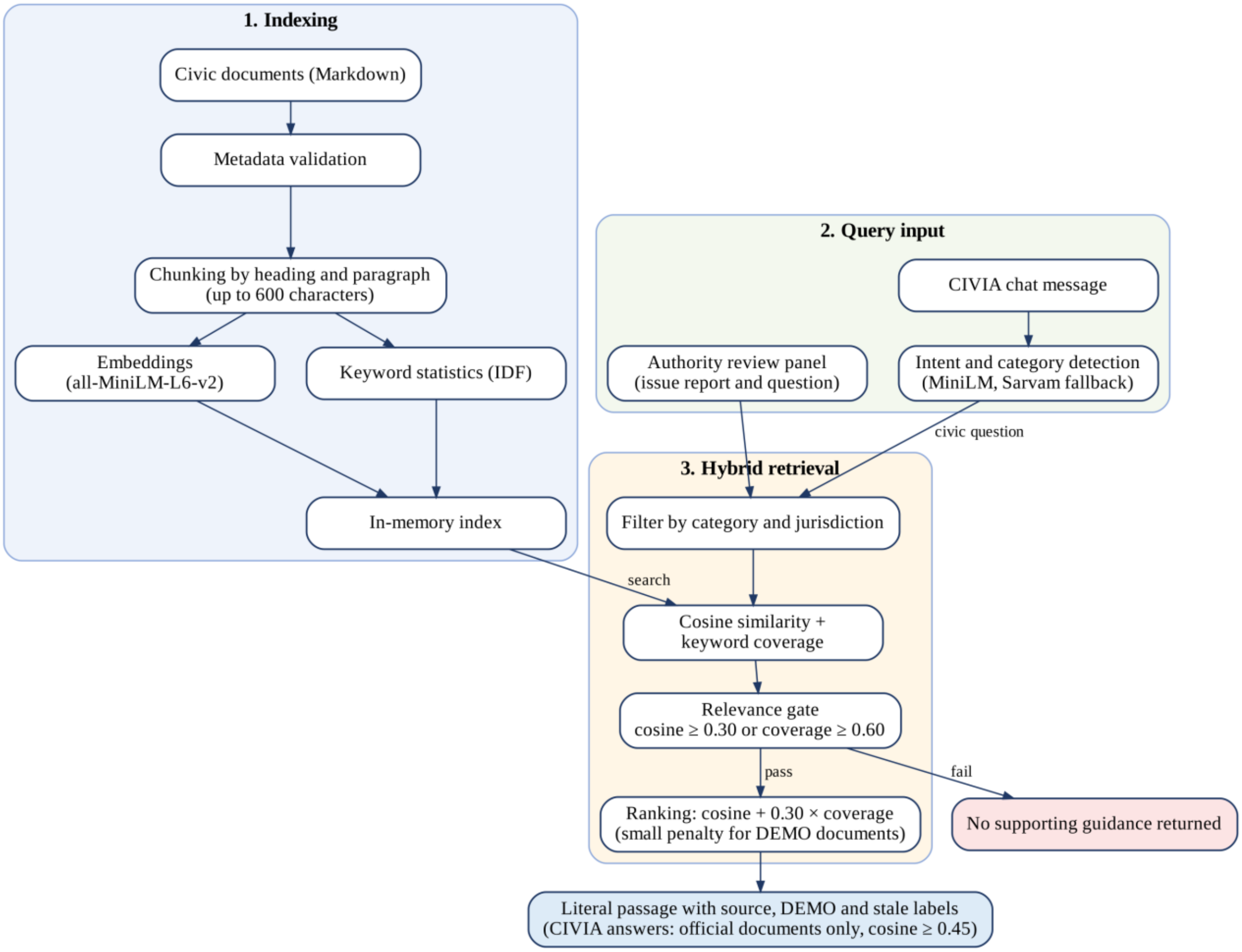

**Figure 33:** Architecture of the retrieval-augmented (RAG) pipeline in CiviTrace AI. Passages are returned as written; no language model rewrites them.

# 10 Discussion and Limitations

**What works:** Detectors do well with larger visual objects like piles of garbage, manholes, water jets, flooding. The 3-colour display helps separate detections in order of high confidence, uncertain confidence, and contextual information. Independently measuring effect on detection accuracy and false alarm reduction has not been performed.

**What doesn’t work:** ***Detectors do poorly with things like cracks in the street***, broken street lights etc. This explains the current low score of the detector on street lights. Current challenges:

- The **application has been demonstrated** using several example photographs of water leaks, displaying some predicted water leak detections with **confidence and Evidence Trust scores, GPS coordinates and some warning of manual review**. Thus far these tests do not illustrate real-world application. Real performance will need to be evaluated using original photographs of water leaks captured by end users with their mobile devices.
- **Too small a sample size in the test data set.** For manholes there are 27 photos and 73 for traffic lights.
- **User data simulated in some cases.** No actual before and after photographs exist.
- **Weights can be set by the user.** Accuracy of **Evidence Trust** cannot be verified.
- **User can use multiple accounts to submit fake reviews with real photos.**
- **Limitations of public infrastructure scope screening.** Currently, scope screening is able to detect several images taken indoors and in private spaces. It struggles to distinguish other images as either public or private infrastructure, especially images with few surroundings. For further improvement more locally collected images would have to be added to the training set.
- **Route validation.** The route taken by the user on the map has not yet been evaluated.
- **Only one model is processed at a time.**
- **Database locking errors occur when the entire test suite is run as a single test.**
- **No IoT device or municipal system implementation.** Training to find other incidents of street light vandalism is not yet possible.

## 10.1 Ethics and Responsible Use

***The system is strictly advisory***. No reports will be deleted without notifying the users first. Officers do not see the name of the responder. For privacy of residents, only approximate location is shown on missions. Original copies of reports have faces and camera metadata on them, so access controls and a retention policy must be implemented. Compliance with any existing laws has not been evaluated.

More work is needed to develop image access policies, as well as data retention and privacy policies. Before the system can be fully deployed, these policies will need to be developed, implemented and evaluated. For now, the system should only be used by trained personnel.

# 11 Conclusion and Future Work

We introduced ***coarse-to-fine evidence verification*** in civic reporting with **CiviTrace AI**. Detectors were effective in identifying manholes (**mAP50** 0.895), floods (0.839), leaks (0.835) and waste (0.830) on the available public data set. They did poorly for road cracks and traffic light damages. **Precision** limits for the other categories remained unaffected during test set validation. False negatives were incurred during same spot test evaluations.

The following represents potential future tasks in order of increasing value: ***performing a supervised field trial*** using the actual devices of officers, obtaining real citizen report photos, and obtaining before and after report photos, creating more annotated data for damaged traffic lights and road cracks, calculating weights to assign level of trust to report evidence, finishing detector benchmarking and moving to GPU serving. Until a field trial is done ***the system can be used under human supervision***.